\documentclass{alibaba-nlp}
\usepackage{hyperref}
\usepackage{url}
\usepackage{amsmath, amsthm}
\usepackage{enumitem}
\usepackage{booktabs}
\usepackage{multirow}
\usepackage{graphicx}
\usepackage{amssymb}
\usepackage{tabularx}
\usepackage{xcolor}
\usepackage{microtype}
\usepackage{titletoc}
\usepackage{xspace}
\usepackage{listings,fontawesome5}
\usepackage[most]{tcolorbox}

\definecolor{prompt-bg}{RGB}{250,250,255}
\definecolor{prompt-border}{RGB}{70,90,140}
\definecolor{prompt-title-bg}{RGB}{70,90,140}
\definecolor{prompt-title-fg}{RGB}{255,255,255}
\definecolor{prompt-leftbar}{RGB}{90,110,160}

\lstdefinestyle{promptstyle}{
    basicstyle=\ttfamily\scriptsize,
    breaklines=true,
    backgroundcolor=\color{prompt-bg},
    frame=none, numbers=none,
    columns=fullflexible,
    keepspaces=true,
    showspaces=false,
    showstringspaces=false,
    tabsize=2,
    lineskip=-0.8pt,
}

\newtcolorbox{promptbox}[1]{
    enhanced, breakable,
    arc=2pt, boxrule=0.6pt,
    colframe=prompt-leftbar!50!prompt-border,
    colback=prompt-bg,
    coltitle=prompt-title-fg,
    fonttitle=\bfseries\footnotesize,
    title={\strut #1},
    titlerule=0pt,
    toptitle=1pt, bottomtitle=0pt,
    top=1pt, bottom=1pt, left=6pt, right=5pt,
    boxsep=0pt,
    colbacktitle=prompt-title-bg,
    before title={\faRobot\hspace{0.25em}},
}
\newtheorem{definition}{Definition}

\newcommand{\benchmarkname}{\textsc{MG-LVR}\xspace}
\title{Demystifying Spatiotemporal Scaling Laws of Multimodal Video Embeddings}

\author[1,2]{Zhuoning Guo}
\author[2]{Tingyu Song}
\author[2]{Mingxin Li}
\author[2]{Yanzhao Zhang}
\author[2]{Dingkun Long}
\author[2]{Pengjun Xie}
\author[1]{Xiaowen Chu}

\affiliation[1]{AI Thrust, HKUST(GZ)}
\affiliation[2]{Tongyi Lab, Alibaba Group}

\hypersetup{
    pdftitle={Demystifying Spatiotemporal Scaling Laws of Multimodal Video Embeddings},
    pdfauthor={Zhuoning Guo, Tingyu Song, Mingxin Li, Yanzhao Zhang, Dingkun Long, Pengjun Xie, Xiaowen Chu}
}

\abstract{

Long-video retrieval encompasses a wide spectrum of queries, from broad thematic summaries to fleeting moments. Yet video embedding models typically operate on sparsely sampled observations, making the allocation of visual tokens central to the quality of a representation. We introduce MG-LVR, a benchmark of multi-granular queries over 4,844 long videos, constructed via a sparse-to-dense, semantics-aware pipeline. Across 23 multimodal embedding models, fine-grained R@1 at eight sampled frames is on average 80.0\% lower than coarse-grained R@1. We investigate spatiotemporal scaling and reveal how the value of spatial resolution depends on temporal density, how the preferred token allocation varies with query granularity and model, and how training density shapes the resulting representation. Motivated by the sensitivity to frame-count mismatch, we introduce Video Embedding Waterfall (VEterfall), a progressive self-distillation framework that treats the model's own dense-observation embeddings as privileged supervision for its sparse-observation counterpart. At the 4F-100T target density, VEterfall improves GVE-3B fine-grained R@1 from 0.132 to 0.158 (19.7\% relative). Beyond the specific video setting, this approach suggests a perspective on embedding self-improvement: scaling the observation budget during training can provide supervision for a more economical representation at inference.

}

\date{December 27, 2026}
\contact{Zhuoning Guo (\email{zguo772@connect.hkust-gz.edu.cn})}
\projectleader{Dingkun Long (\email{dingkun.ldk@alibaba-inc.com})}
\correspondingauthor{Xiaowen Chu (\email{xwchu@hkust-gz.edu.cn})}

\begin{document}

\maketitle
\begin{figure}[t]
    \centering
    \includegraphics[width=\linewidth]{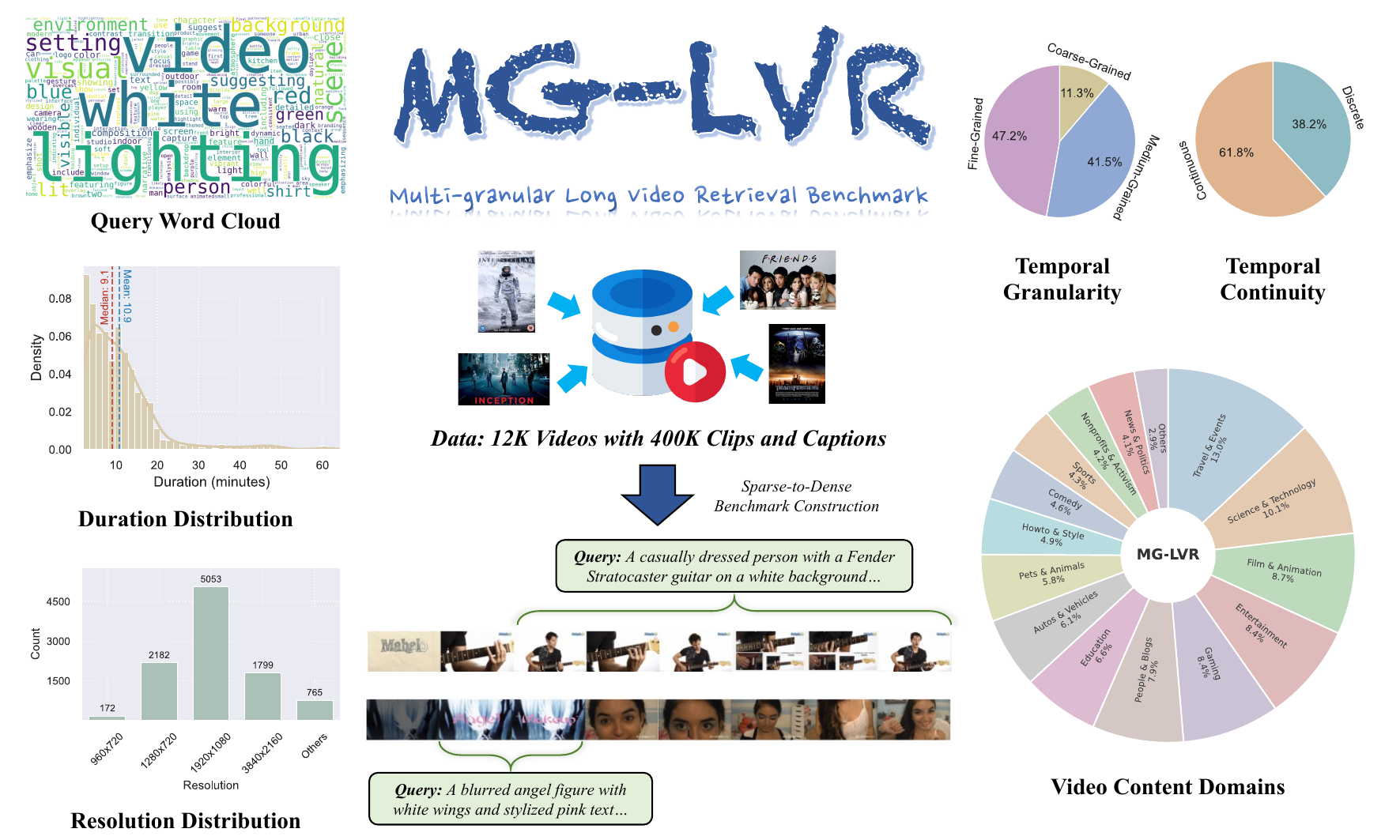}
    \caption{Overview of Multi-granular Long Video Retrieval (MG-LVR) benchmark.}
    \label{fig:statistics}
    
\end{figure}

\section{Introduction}

Text-video retrieval is commonly evaluated using short clips paired with queries that summarize most of their content~\citep{wang2025cross}, and also serves as a retrieval stage in video recommender systems~\citep{guo2026gpu}. This assumption does not hold for long videos, which span many scenes and events~\citep{henschel2025streamingt2v,weng2024longvlm} while supporting queries that may refer either to the overall theme or to a moment lasting only a few seconds~\citep{xiao2022video,chen2023joint}. Since encoding every frame at full resolution is prohibitively expensive~\citep{hu2022mmsampler}, video embedding models must sample in both time and space~\citep{guo2025gve,zhu2025dynamic}. These two axes control different information: the number of frames determines which moments are observed, whereas the number of spatial tokens determines how much detail is retained from each observation. Long-video retrieval therefore requires more than selecting a total visual-token budget: it calls for understanding how that budget is allocated across the two axes and how different allocations affect retrieval at different query granularities. We view this problem as observational scaling---scaling the information presented to an embedding model, rather than its parameter count or the volume of its training data.

Studying these effects calls for long-form videos with queries spanning distinct temporal granularities. In short-clip datasets such as MSR-VTT~\citep{xu2016msr} and DiDeMo~\citep{anne2017localizing}, sparse sampling covers a substantial fraction of each video and provides limited scope for studying long-range evidence loss. LoVR~\citep{cai2025lovr} extends retrieval to long videos; the long-video split considered in our comparison uses full-video captions. Aggregate performance alone cannot distinguish performance across localized and global evidence, motivating long-form evaluation with explicit granularity strata.

We introduce the Multi-Granular Long Video Retrieval (\benchmarkname) benchmark to provide this evaluation setting (Figure~\ref{fig:statistics}). Instead of generating queries directly from whole-video summaries, the construction pipeline first discovers semantically coherent retrieval units, including isolated clips and clip groups distributed across the timeline, and then synthesizes and filters candidate queries for each unit. Temporal granularity is defined by the fraction of the video covered by the supporting intervals, while temporal continuity records whether those intervals are concentrated or dispersed. The resulting benchmark contains 9,971 queries over 4,844 long videos. Across the evaluated 23 models, we observe a pronounced granularity gap: at eight sampled frames, fine-grained R@1 is 80.0\% lower than coarse-grained R@1 on average across models and the gap persists in the matched model subset as frame count increases.

We use \benchmarkname to study test-time and training-time scaling across CLIP-based~\citep{gorti2022x} and MLLM-based models~\citep{kong2025modality}. In our test-time sweeps, spatial resolution provides the largest gains when only a few frames are available; its marginal value decreases and sometimes reverses as temporal coverage grows. Under a fixed token budget, the best tested allocation is model- and granularity-dependent. Several models allocate more of the budget to frames for fine-grained queries than for coarse-grained queries, consistent with the need to observe brief events before representing their details. Equal token counts therefore do not imply equal visual evidence.

Training density also shapes the learned embedding. On a Qwen2.5-VL backbone trained for video retrieval, models trained with high spatial density transfer well across test resolutions. Temporal density behaves differently: the measured effects of changing the frame count between training and inference exhibit frame-count anchoring. The mismatch penalty is bidirectional and depends on granularity. In the endpoint comparison, fine-grained retrieval is the only stratum for which dense training followed by sparse inference incurs the larger penalty. This is the deployment regime in which the model has access to rich temporal evidence during training but must operate with few frames at inference.

This fine-grained dense-to-sparse failure motivates Video Embedding Waterfall (VEterfall), a progressive self-distillation framework for transferring video embeddings across sampling densities. At each stage, a frozen teacher encodes the video at a higher density, while a same-architecture student learns from a lower-density input. The student then becomes the teacher for the next stage, allowing the model to move from dense to sparse sampling without changing the inference architecture. The source of additional supervision is not another, larger model, but the model itself operating with a richer observation budget. On GVE-3B, the two-stage instantiation reduces the nominal input token budget by $16\times$ from the dense source configuration and improves fine-grained R@1 from 0.132 to 0.158 over the pretrained model at the same 4F-100T target density. This offers a way to channel the benefits of observational scaling into the model's own parameters rather than paying the full observation cost at retrieval time.

In summary, our contributions are: (1) \benchmarkname, a benchmark that explicitly represents temporal granularity and continuity in long-video retrieval; (2) a spatiotemporal scaling study that identifies the granularity gap, granularity-dependent token allocation, resolution robustness, and frame-count anchoring; and (3) VEterfall, a progressive privileged-observation self-distillation framework that transfers dense-input representations into sparse-input embeddings and improves GVE-3B retrieval at the target density.
\begin{table}[t]
\centering
\small
\caption{Comparison of text-video retrieval benchmarks considered in this work. \textbf{MG-LVR} jointly represents long-form videos, three query-granularity strata, and continuous or discrete temporal evidence. \textbf{Gran.}: Temporal granularity of queries, including fine~(FN), medium~(MD), and coarse~(CR)-grained; \textbf{Cont.}: Temporal continuity of queries, including discrete~(DC) and continuous~(CT). LoVR's entry describes its long-video split. \#~Word denotes mean query length in words.}
\label{tab:benchmark_comparison}
\begin{tabularx}{\textwidth}{l *{6}{>{\centering\arraybackslash}X}}
\toprule
\textbf{Dataset} & \textbf{\#~Query} & \textbf{\#~Corpus} & \textbf{Dur~(s)} & \textbf{\#~Word} & \textbf{Gran.} & \textbf{Cont.} \\
\midrule
MSRVTT~\citep{xu2016msr} & 1,000 & 1,000 & 15.0 & 9.4 & CR & CT \\
DiDeMo~\citep{anne2017localizing} & 1,004 & 1,004 & 53.9 & 29.1 & CR & CT \\
TVR~\citep{lei2020tvr} & 10,895 & 2,179 & 76.2 & 13.4 & FN, MD & CT \\
ActivityNet Captions~\citep{krishna2017dense} & 18,000 & 4,917 & 117.6 & 14.8 & FN, MD & CT \\
LoVR~\citep{cai2025lovr} & 100 & 467 & 1560.3 & 17364.5 & CR & CT \\
VDC~\citep{chai2024auroracap} & 1,000 & 1,027 & 30.1 & 508.0 & CR & CT \\
\midrule
\textbf{MG-LVR (Ours)} & 9,971 & 4,844 & 705.9 & 44.7 & All & Both \\
\bottomrule
\end{tabularx}

\end{table}

\section{Related Works}

\subsection{Video Retrieval Benchmarks}

Early text-video retrieval benchmarks such as MSR-VTT~\citep{xu2016msr} and DiDeMo~\citep{anne2017localizing} consist of short clips, limiting their use for studying sparse sampling over long durations. Subsequent benchmarks have extended the scope in complementary directions: LoVR~\citep{cai2025lovr,liang2026lovr} targets retrieval over long-form videos, while TVR~\citep{lei2020tvr} and ActivityNet Captions~\citep{krishna2017dense} provide fine-grained temporal annotations for partially relevant video retrieval~\citep{dong2022partially}. \benchmarkname pairs a long-form corpus with explicit duration-ratio strata to support the spatiotemporal comparisons studied here. Complementary task formulations include moment retrieval and multimodal correspondence: MomentSeeker~\citep{yuan2025momentseeker} retrieves moments within long videos, whereas MUVR~\citep{feng2025muvr} uses video-centric multimodal queries and multi-level visual correspondence under one-to-many retrieval. In contrast, MG-LVR ranks full videos for text-only queries with a designated target video and duration-ratio strata. This makes temporal support an explicit diagnostic variable for sampling studies rather than treating moment localization or multimodal query matching as the task itself.

\subsection{Video Embedding Models}

Video-language embedding models range from frame-level temporal aggregation~\citep{luo2022clip4clip} to dedicated spatiotemporal encoders. Two model families are central to our evaluation. CLIP-based models extend contrastive image-text pretraining to video, with representative examples including InternVideo2~\citep{wang2024internvideo2} and X-Pool~\citep{gorti2022x}. MLLM-based models repurpose large multimodal language models for embedding extraction, as exemplified by GVE~\citep{guo2025gve}, Qwen3-VL-Embedding~\citep{qwen3vlembedding}, and other modality-unified approaches~\citep{kong2025modality}. Scaling studies have examined model size and training data volume; complementary work~\citep{zhu2025dynamic} studies power-law scaling with respect to frame count and caption density on short clips. The present work differs by evaluating end-to-end multimodal embedding models on long-form video, decomposing sampling into spatial and temporal axes, and treating query granularity as an explicit evaluation variable. We further introduce VEterfall to adapt a video embedding model from dense to sparse sampling through progressive self-distillation. Earlier work explores multi-step teacher-assistant distillation~\citep{mirzadeh2020teacher}, sparse-frame classification~\citep{bhardwaj2018seen}, and knowledge distillation for partially relevant video retrieval~\citep{dong2023dual}. Multi-vector late interaction~\citep{reddy2025videocolbert}, flexible patch sizes~\citep{beyer2023flexivit}, and nested visual tokens~\citep{cai2025matryoshka} offer complementary mechanisms for fine-grained representation and compute adaptation. VEterfall changes the sampling density while preserving a video embedding architecture, rather than reducing model capacity or learning a query-dependent sampler.

\paragraph{Self-Distillation with Privileged Information.}
Generalized distillation~\citep{lopezpaz2016privileged} studies learning from richer inputs available at training time. The principle of a model teaching itself with privileged context has also been explored for language generation~\citep{zhao2026opsd}. In video embedding, observation density offers a natural way to create asymmetric information within the same model lineage: the teacher has access to richer visual evidence, while the student learns to represent a more economical view of the same input.
\section{Rethinking Text-Video Retrieval Evaluation}
\label{sec:benchmark}

Global-matching formulations of text-video retrieval pair a video with a query describing its overall content. Long multi-scene videos also admit queries supported by only a subset of their frames. User intent may range from identifying a moment of a few seconds within an hour-long lecture to capturing the overarching theme of an entire documentary, imposing qualitatively different demands on spatiotemporal sampling and representation density.

As shown in Figure~\ref{fig:statistics}, \benchmarkname formalizes \textit{temporal granularity} as an explicit evaluation axis. Rather than treating evidence duration as an incidental property of a query~\citep{lei2020tvr,krishna2017dense}, \benchmarkname uses an automated pipeline that discovers retrieval units through semantic relationships among clips and stratifies queries by their temporal support. This allows systematic study of how models navigate the spectrum from localized events to global narratives. The resulting benchmark contains $9,971$ queries paired with a corpus of $4,844$ videos averaging $705.9$ seconds in duration. As shown in Table~\ref{tab:benchmark_comparison}, \benchmarkname jointly covers all three granularity levels while supporting both single-clip and multi-clip evidence structures. The LLM prompts used in the pipeline are included in Appendix~\ref{app:sec:prompts}.

\subsection{Formulations}
\label{sec:formulation}

\begin{definition}[\textbf{Text-Video Retrieval}]
    Given a text query $q$ and a video corpus $\mathcal{V}$, the task is to identify the target video $v^{*} \in \mathcal{V}$ whose content is described by $q$. The query may refer to any portion of the video, from a brief localized event to the overall theme, with the fraction of relevant content serving as a variable difficulty factor.
\end{definition}

\begin{definition}[\textbf{Temporal Granularity}]
Temporal granularity $G$ is defined as the ratio of relevant content duration to total video length:
\begin{equation}
    G = \frac{|\mathcal{S}(v^{*},\,q)|}{d_{\mathrm{video}}} \in (0,\,1].
    \label{eq:granularity}
\end{equation}
Here $d_{\mathrm{video}}$ is the total duration of the video in seconds, and $\mathcal{S}(v^{*},\,q)$ denotes the set of temporal intervals (possibly multiple) within the target video $v^{*}$ where evidence for query $q$ appears; $|\mathcal{S}(v^{*},\,q)|$ is the total duration of those intervals.
As $G \to 0$, retrieval approaches a needle-in-a-video problem in which the target moment occupies a vanishingly small fraction of the video. For systematic evaluation, we partition the granularity spectrum into three categories: \textbf{Fine-grained (FN)}, \textbf{Medium-grained (MD)}, and \textbf{Coarse-grained (CR)}.
\end{definition}

We use heuristic thresholds of $G \in [0.001, 0.01]$ for FN, $G \in [0.1, 0.3]$ for MD, and $G > 0.3$ for CR, excluding $G \in (0.01, 0.1)$ as a transition buffer. These cutoffs define well-separated diagnostic regimes rather than natural or optimized boundaries; our comparisons concern the resulting narrow-, intermediate-, and broad-support strata, not the exact placement of the thresholds. Threshold sensitivity remains to be evaluated. Queries below the FN lower bound are outside the retained diagnostic strata.

For the temporal distribution of relevant content, we further define temporal continuity $C$ to characterize the structural complexity of each retrieval target:
\begin{equation}
    C = \frac{\sum_{i=1}^{k}(e_i - s_i)}{e_k - s_1} \in (0,\,1],
    \label{eq:continuity}
\end{equation}
where $[s_i, e_i]$ are the $k$ disjoint intervals composing $\mathcal{S}$. A value of $C=1$ indicates continuous evidence (CT), while $C<1$ indicates discrete evidence (DC) distributed across multiple disjoint segments, such as a recurring theme.

Granularity and continuity capture different properties: $G$ measures how much of the video supports a query, while $C$ measures whether that support is concentrated or temporally dispersed. We retain $C$ as structural metadata for each query; the experiments below stratify performance by granularity, not by continuity.

\begin{figure}[t]
    \centering
    \includegraphics[width=\linewidth]{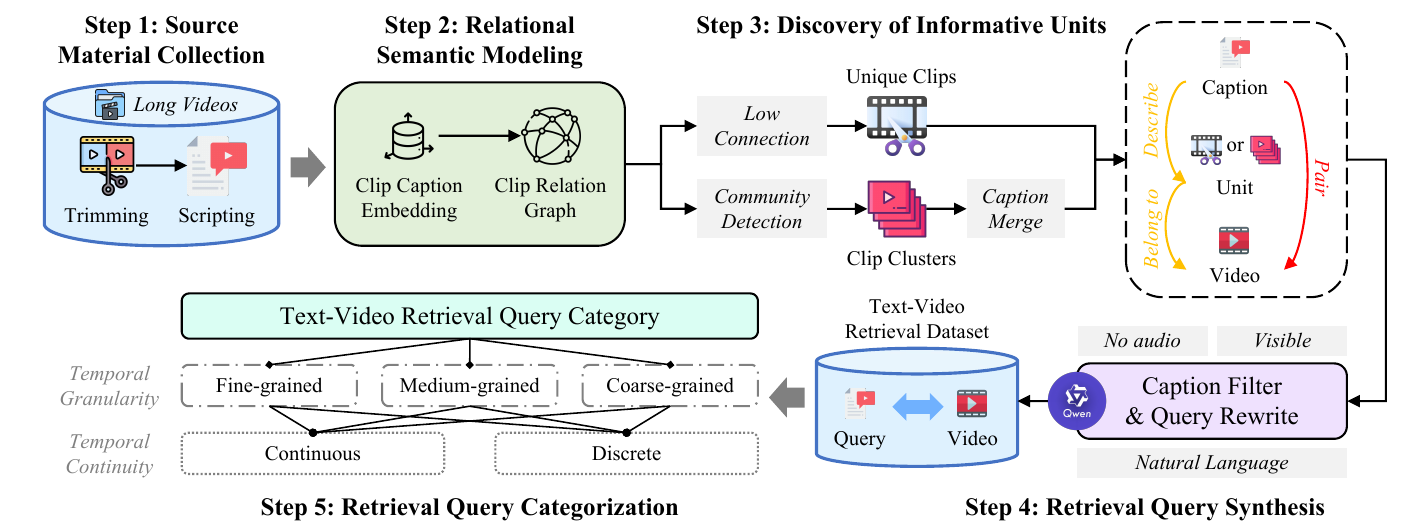}
    \caption{The \benchmarkname construction pipeline. We model long videos as \textit{Clip Relation Graphs} to transform unstructured content into a quantifiable semantic topology. This structural foundation allows for the systematic discovery of retrieval units across varying temporal granularities and continuity levels, which are then synthesized by an LLM into natural language queries.}
    \label{fig:mg-lvr}
\end{figure}

\subsection{\benchmarkname: Sparse-to-Dense Benchmark Construction}
\label{sec:construction}

We construct \benchmarkname through a pipeline that represents each video as a similarity graph over its clips, then extracts retrieval units from this structure. Retrieval units vary across both temporal granularity and evidence composition, covering scenarios where relevant evidence appears in a single clip or across multiple clips at different timestamps.

\paragraph{Step 1: Material Curation.}
We build upon the Vript dataset~\citep{yang2024vript}, selecting long videos ($>120$s) with dense GPT-4V clip-level captions supplied by Vript. The time-aligned source clips and captions serve as semantic proxies and temporal anchors, allowing the pipeline to model video content without re-captioning pixels during construction. Vript supplies the videos and source captions; \benchmarkname adds the Clip Relation Graph, retrieval-unit discovery, granularity annotation, query synthesis and filtering, and stratified human validation.

\paragraph{Step 2: Semantic Topology Modeling.}
Each video is represented as a \textit{Clip Relation Graph}, where nodes correspond to clips and edges encode cosine similarity between their caption embeddings, produced by Qwen3-Embedding-8B~\citep{qwen3embedding}. Clusters of highly connected nodes often correspond to dominant themes, while weakly connected nodes may indicate localized or transient events. The graph discovers candidate evidence units rather than replacing their temporal support: once a unit is selected, its source clip intervals define $\mathcal{S}(v^{*},q)$ and hence $G$ and $C$. Because the embeddings encode captions rather than pixels, candidate discovery remains mediated by captioned visual semantics.

\paragraph{Step 3: Discovery of Informative Units.}
We apply structural constraints to the clip relation graph to extract retrieval units at the desired granularity and evidence composition settings.
\textit{Single-Clip Units:} Individual nodes with nearly zero external connections are selected as standalone retrieval units, yielding $32,984$ candidate units.
\textit{Multi-Clip Units:} These are identified via Louvain community detection~\citep{blondel2008fast} to capture thematically consistent clips that may be dispersed across the timeline, yielding $7,764$ candidate units.

\paragraph{Step 4: Retrieval Query Synthesis.}
An LLM (Qwen3-32B~\citep{yang2025qwen3}) synthesizes natural-language query candidates from the metadata of each unit. For multi-clip units, it generates a holistic description of the relationships among the relevant clips. A refinement pass filters ambiguous descriptions and removes references to audio, speech, and non-visual metadata to enforce the intended visual-only scope.

\paragraph{Step 5: Retrieval Query Categorization.}
We assign each query-video pair to a granularity level (FN, MD, or CR) based on the computed value of $G$. The final benchmark retains $9,971$ queries in total, comprising $4,706$, $4,142$, and $1,123$ queries for FN, MD, and CR, respectively.

The Step~3 counts refer to candidate units. Subsequent synthesis, refinement, collision filtering, and categorization yield the 9,971 retained queries. Appendix~\ref{app:sec:validity} describes the available construction artifacts.

\paragraph{Human Validation.}
To reduce within-video retrieval ambiguity, a cross-modal collision check prunes queries with high semantic similarity to non-target clips in the same video. We then conducted a stratified human audit of $240$ retained query-video pairs, with $80$ pairs from each granularity level (FN, MD, CR). Two annotators independently reviewed every pair using four criteria. \emph{Target-unit correctness} (Corr.) indicates whether the intended retrieval unit supports the query. \emph{Evidence coverage} (Cov.) checks whether the query covers the key evidence in that unit. \emph{Ambiguity with non-target clips} (Ambig.) flags cases where another clip in the same video could also satisfy the query. \emph{Non-visual leakage} (Leak.) flags dependence on audio, speech, or metadata outside the intended visual scope. A third annotator resolved disagreements.

Table~\ref{tab:audit} reports the results for each stratum and for the full audit sample. Overall, Corr. is $96.3\%$, Cov. is $95.0\%$, Ambig. is $2.5\%$, and Leak. is $0.8\%$. Corr. remains at least $95.0\%$ and Cov. remains at least $93.8\%$ in every stratum. Ambig. is at most $3.8\%$, and Leak. is at most $1.3\%$. Agreement across the two annotators is Cohen's $\kappa=0.85$. This audit evaluates the quality of retained pairs in the sampled strata. Cov. and Ambig. are sample-level indicators of false negative and false positive risk. They are not estimates of dataset-wide recall.

\begin{table}[t]
  \centering
  \small
  \caption{Stratified human audit of \benchmarkname. All values except \#Pairs are percentages. Within this sample, Cov.\ is a proxy for false-negative risk and Ambig.\ for false-positive risk. Overall IAA: Cohen's $\kappa=0.85$.}
  \label{tab:audit}
  \begin{tabular}{lccccc}
    \toprule
    Split & \#Pairs & Corr. & Cov. & Ambig. & Leak. \\
    \midrule
    FN & 80 & 95.0 & 93.8 & 3.8 & 1.3 \\
    MD & 80 & 96.3 & 95.0 & 2.5 & 1.3 \\
    CR & 80 & 97.5 & 96.3 & 1.3 & 0.0 \\
    Overall & 240 & 96.3 & 95.0 & 2.5 & 0.8 \\
    \bottomrule
  \end{tabular}
\end{table}

\paragraph{Construction Validity.}
Because the pipeline reads inherited captions rather than pixels, we separate what the current evidence checks from what remains untested. The caption graph discovers candidate retrieval units. The numerical $G$ and $C$ values of a selected unit are computed from its source clip intervals, not from an embedding or similarity score. The graph builder can affect which units enter the benchmark, but it does not directly assign their granularity or continuity values. The main granularity comparisons are also made within each evaluated model across FN, MD, and CR. Comparing a model with itself means that an absolute advantage for one evaluation model family cannot by itself explain the FN, MD, and CR ordering. This comparison does not rule out construction effects on the queries, retained strata, absolute scores, or model rankings. The single-target protocol also does not exhaustively label other relevant videos in the corpus; the intra-video collision check and retained-pair audit cannot exclude cross-video alternative positives. Query specificity and construction style may covary with granularity.

The stratified audit in Table~\ref{tab:audit} checks four quality dimensions for retained pairs and reports at least $95.0\%$ target-unit correctness and $93.8\%$ evidence coverage in each stratum, with Cohen's $\kappa=0.85$. We use this result as evidence about the audited sample, not as proof of dataset-wide recall or model-neutral construction. Caption omissions and hallucinations may still propagate from the inherited captions. Resolving these remaining concerns requires threshold sensitivity tests, an audit against the source videos, and construction with alternative models. Appendix~\ref{app:sec:validity} states these validity and artifact boundaries.

\begin{table}[t]
\centering
\footnotesize
\caption{Multi-granularity retrieval performance of all baselines at 8 uniformly sampled frames per video. \textbf{Bold} and \underline{underline} indicate the best and second-best results within each model group, respectively.}
\label{tab:main_results_8f}
\begin{tabular}{lcccccccc}
\toprule
& \multicolumn{2}{c}{Overall} & \multicolumn{2}{c}{FN} & \multicolumn{2}{c}{MD} & \multicolumn{2}{c}{CR} \\
\cmidrule(lr){2-3}\cmidrule(lr){4-5}\cmidrule(lr){6-7}\cmidrule(lr){8-9}
Model & R@1 & MRR & R@1 & MRR & R@1 & MRR & R@1 & MRR \\
\midrule
InternVideo2-1B         & 0.2398 & 0.3216 & 0.0803 & 0.1383 & 0.3390 & 0.4435 & 0.5423 & 0.6398 \\
ViCLIP                  & 0.2659 & 0.3491 & 0.1054 & 0.1714 & 0.3790 & 0.4772 & 0.5209 & 0.6207 \\
CLIP4Clip               & 0.2696 & 0.3561 & 0.1067 & 0.1703 & 0.3660 & 0.4757 & 0.5966 & 0.6938 \\
InternVideo2-6B         & 0.2890 & 0.3757 & 0.1069 & 0.1756 & 0.4029 & 0.5093 & 0.6322 & 0.7215 \\
VideoCLIP-XL            & \underline{0.3914} & \underline{0.4794} & \underline{0.1687} & \underline{0.2488} & \underline{0.5449} & \underline{0.6466} & \textbf{0.7587} & \textbf{0.8293} \\
LanguageBind            & \textbf{0.4194} & \textbf{0.5046} & \textbf{0.1997} & \textbf{0.2811} & \textbf{0.5787} & \textbf{0.6728} & \underline{0.7524} & \underline{0.8204} \\
\midrule
GME-2B                  & 0.2793 & 0.3642 & 0.1128 & 0.1783 & 0.3754 & 0.4816 & 0.6224 & 0.7101 \\
Unite-2B                & 0.2875 & 0.3728 & 0.1169 & 0.1834 & 0.3889 & 0.4936 & 0.6287 & 0.7213 \\
Ops-MM-2B               & 0.3085 & 0.3893 & 0.1258 & 0.1918 & 0.4211 & 0.5180 & 0.6589 & 0.7416 \\
VLM2Vec-V2              & 0.3089 & 0.3870 & 0.1243 & 0.1833 & 0.4162 & 0.5147 & 0.6866 & 0.7695 \\
GVE-3B                  & \underline{0.3747} & \underline{0.4593} & \underline{0.1583} & \underline{0.2358} & \underline{0.5128} & \underline{0.6100} & \textbf{0.7720} & \textbf{0.8397} \\
Qwen3-VL-Emb-2B         & \textbf{0.3914} & \textbf{0.4751} & \textbf{0.1723} & \textbf{0.2481} & \textbf{0.5386} & \textbf{0.6348} & \underline{0.7667} & \underline{0.8375} \\
\midrule
U-MARVEL                & 0.1169 & 0.1919 & 0.0368 & 0.0784 & 0.1526 & 0.2501 & 0.3215 & 0.4528 \\
LamRA-Ret               & 0.1885 & 0.2671 & 0.0858 & 0.1414 & 0.2566 & 0.3516 & 0.3678 & 0.4822 \\
GME-7B                  & 0.3161 & 0.4018 & 0.1309 & 0.2004 & 0.4278 & 0.5326 & 0.6803 & 0.7630 \\
BGE-VL                  & 0.3201 & 0.4000 & 0.1362 & 0.2018 & 0.4425 & 0.5376 & 0.6394 & 0.7228 \\
B3-7B                   & 0.3475 & 0.4282 & 0.1519 & 0.2211 & 0.4657 & 0.5627 & 0.7311 & 0.7999 \\
Ops-MM-7B               & 0.3546 & 0.4357 & 0.1538 & 0.2258 & 0.4778 & 0.5733 & 0.7418 & 0.8076 \\
RzenEmbed               & 0.3707 & 0.4541 & 0.1498 & 0.2246 & 0.5118 & 0.6101 & 0.7756 & 0.8402 \\
Unite-7B                & 0.3733 & 0.4591 & 0.1664 & 0.2453 & 0.5007 & 0.6011 & 0.7703 & 0.8312 \\
UniME-V2                & 0.3881 & 0.4721 & 0.1575 & 0.2338 & 0.5447 & 0.6415 & 0.7774 & 0.8458 \\
GVE-7B                  & \underline{0.4121} & \underline{0.4960} & \underline{0.1813} & \underline{0.2634} & \underline{0.5652} & \underline{0.6590} & \underline{0.8148} & \underline{0.8693} \\
Qwen3-VL-Emb-8B         & \textbf{0.4492} & \textbf{0.5269} & \textbf{0.2102} & \textbf{0.2861} & \textbf{0.6106} & \textbf{0.6993} & \textbf{0.8557} & \textbf{0.9002} \\
\bottomrule
\end{tabular}
\end{table}

\begin{table}[t]
\centering
\footnotesize
\caption{Multi-granularity retrieval performance of 13 MLLM-based baselines at 128 uniformly sampled frames per video. \textbf{Bold} and \underline{underline} indicate the best and second-best results within each model group, respectively.}
\label{tab:main_results_128f}
\begin{tabular}{lcccccccc}
\toprule
& \multicolumn{2}{c}{Overall} & \multicolumn{2}{c}{FN} & \multicolumn{2}{c}{MD} & \multicolumn{2}{c}{CR} \\
\cmidrule(lr){2-3}\cmidrule(lr){4-5}\cmidrule(lr){6-7}\cmidrule(lr){8-9}
Model & R@1 & MRR & R@1 & MRR & R@1 & MRR & R@1 & MRR \\
\midrule
GME-2B                  & 0.3576 & 0.4470 & 0.1575 & 0.2378 & 0.4947 & 0.5974 & 0.6910 & 0.7689 \\
Unite-2B                & 0.3802 & 0.4673 & 0.1698 & 0.2494 & 0.5321 & 0.6305 & 0.7017 & 0.7783 \\
Ops-MM-2B               & 0.4098 & 0.4956 & 0.1872 & 0.2729 & 0.5751 & 0.6651 & 0.7329 & 0.8040 \\
VLM2Vec-V2              & 0.4369 & 0.5190 & 0.2129 & 0.2926 & 0.6045 & 0.6936 & 0.7569 & 0.8236 \\
Qwen3-VL-Emb-2B         & \underline{0.4901} & \underline{0.5710} & \underline{0.2318} & \underline{0.3227} & \textbf{0.6849} & \textbf{0.7640} & \textbf{0.8540} & \textbf{0.9000} \\
GVE-3B                  & \textbf{0.4914} & \textbf{0.5732} & \textbf{0.2433} & \textbf{0.3314} & \underline{0.6801} & \underline{0.7624} & \underline{0.8353} & \underline{0.8881} \\
\midrule
GME-7B                  & 0.4171 & 0.5057 & 0.1785 & 0.2651 & 0.5942 & 0.6909 & 0.7640 & 0.8307 \\
UniME-V2                & 0.4461 & 0.5290 & 0.2004 & 0.2841 & 0.6260 & 0.7146 & 0.8121 & 0.8705 \\
Ops-MM-7B               & 0.4708 & 0.5519 & 0.2316 & 0.3193 & 0.6497 & 0.7320 & 0.8130 & 0.8628 \\
Unite-7B                & 0.4736 & 0.5584 & 0.2340 & 0.3244 & 0.6497 & 0.7379 & 0.8281 & 0.8773 \\
GVE-7B                  & 0.5075 & 0.5869 & \underline{0.2663} & \underline{0.3567} & 0.6900 & 0.7662 & 0.8451 & 0.8900 \\
RzenEmbed               & \underline{0.5112} & \underline{0.5889} & 0.2401 & 0.3290 & \underline{0.7228} & \underline{0.7972} & \underline{0.8664} & \underline{0.9095} \\
Qwen3-VL-Emb-8B         & \textbf{0.5488} & \textbf{0.6220} & \textbf{0.2871} & \textbf{0.3786} & \textbf{0.7501} & \textbf{0.8137} & \textbf{0.9029} & \textbf{0.9355} \\
\bottomrule
\end{tabular}
\end{table}

\section{Spatiotemporal Scaling Laws: Experiments, Analysis, and Discoveries}
\label{sec:scaling}

Using \benchmarkname as a controlled testbed, we analyze how spatiotemporal sampling density affects retrieval performance across query granularity levels. The analysis proceeds in three phases: (i) comparison under a common frame budget; (ii) test-time scaling, in which spatial and temporal densities are varied during inference; and (iii) training-time scaling on a single backbone, in which the density used during video-embedding training is varied to examine its association with the resulting embeddings. We use these controlled density sweeps to identify empirical scaling regularities and trade-offs across the tested operating points.

\subsection{Experimental Setup}

\paragraph{Model Selection.}
The evaluation panel spans two model families and several parameter scales: 6 CLIP-based models and 17 MLLM-based models. Density and granularity trends are reported for these checkpoints.

CLIP-based models:
CLIP4Clip~\citep{luo2022clip4clip} (87M);
ViCLIP~\citep{wang2023internvid} (0.4B);
VideoCLIP-XL~\citep{wang2024videoclip} (0.4B);
LanguageBind-Video-Huge-V1.5~\citep{zhu2024languagebind} (1.2B);
InternVideo2-Stage2-1B~\citep{wang2024internvideo2} (1.4B);
InternVideo2-Stage2-6B~\citep{wang2024internvideo2} (6.4B).

MLLM-based models:
gme-Qwen2-VL-2B-Instruct~\citep{Zhang_2025_CVPR} (GME-2B, 2.2B);
Unite-Base-Qwen2-VL-2B~\citep{kong2025modality} (Unite-2B, 2.2B);
VLM2Vec-V2.0~\citep{meng2025vlm2vec} (VLM2Vec-V2, 2.2B);
Ops-MM-embedding-v1-2B~\citep{ops} (Ops-MM-2B, 2.2B);
GVE-3B~\citep{guo2025gve} (GVE-3B, 3.8B);
Qwen3-VL-Embedding-2B~\citep{qwen3vlembedding} (Qwen3-VL-Emb-2B, 2.1B);
BGE-VL-v1.5-mmeb~\citep{zhou2024megapairs} (BGE-VL, 7.6B);
UniME-V2-LLaVA-OneVision-8B~\citep{gu2025unime} (UniME-V2, 8.0B);
B3-Qwen2-7B~\citep{thirukovalluru2025breaking} (B3-7B, 8.3B);
gme-Qwen2-VL-7B-Instruct~\citep{Zhang_2025_CVPR} (GME-7B, 8.3B);
Unite-Base-Qwen2-VL-7B~\citep{kong2025modality} (Unite-7B, 8.3B);
Ops-MM-embedding-v1-7B~\citep{ops} (Ops-MM-7B, 8.3B);
U-MARVEL-Qwen2VL-7B-Instruct~\citep{li2026umarvel} (U-MARVEL, 8.3B);
LamRA-Ret-Qwen2.5VL-7B~\citep{liu2025lamra} (LamRA-Ret, 8.3B);
GVE-7B~\citep{guo2025gve} (GVE-7B, 8.3B);
RzenEmbed-7B~\citep{jian2025rzenembed} (RzenEmbed, 8.3B);
Qwen3-VL-Embedding-8B~\citep{qwen3vlembedding} (Qwen3-VL-Emb-8B, 8.1B).

\paragraph{Evaluation Protocol.}
We rank videos across the full corpus for text-only queries, using one designated target video per query. Retrieval performance is measured using Recall@1 (R@1) and Mean Reciprocal Rank (MRR) across three query granularity levels: Fine-grained (FN), Medium-grained (MD), and Coarse-grained (CR). Overall metrics are micro-averaged over all benchmark queries. The total visual token budget per video is defined as $N_{\text{total}} = F \times T$, where $F$ denotes the number of uniformly sampled frames and $T$ denotes the number of spatial tokens per frame as determined by the visual encoder. Within each controlled sweep, $F$ and $T$ are varied while the remaining experimental factors are held fixed. Because visual encoders differ in patching, pooling, and tokenization, the same nominal $T$ need not represent identical image resolution or computation across backbones; spatial-token comparisons are therefore interpreted primarily within a model rather than as an absolute cross-model control.

\subsection{Baseline Comparison}
\label{sec:baseline}

All 23 models are evaluated at 8 frames, providing the common comparison in Table~\ref{tab:main_results_8f}; 13 MLLM-based models are also reported at 128 frames in Table~\ref{tab:main_results_128f}, and 32-frame results for 17 models appear in Appendix~\ref{app:sec:32f}. At 8 frames, FN R@1 is below CR R@1 for every model. The relative reduction, $(\mathrm{CR}-\mathrm{FN})/\mathrm{CR}$, ranges from $73.5\%$ to $88.6\%$, with a median of $79.7\%$ and a mean of $80.0\%$. The six CLIP-based models exhibit a mean relative reduction of $80.2\%$, and FN MRR is below CR MRR for all 23 models; the mean absolute CR--FN R@1 gap is 0.5337 (minimum 0.2820). For the matched 13-model subset, the mean absolute CR--FN gap remains nearly unchanged from 8 to 128 frames ($0.5839$ versus $0.5818$), while the mean relative reduction narrows from $79.6\%$ to $72.9\%$. For example, Qwen3-VL-Emb-8B improves from $0.2102$ to $0.2871$ FN R@1 when sampling increases from 8 to 128 frames, yet remains far below its 8-frame CR R@1 of $0.8557$. The persistent FN--CR separation across the common model subsets illustrates the benchmark's value as a granularity stress test.

\paragraph{Qualitative Example.}
One representative FN query asks for ``golden-yellow prayer books with red borders and Tibetan script.'' The target evidence appears only in a brief segment, whereas the top-ranked video shows rows of colorful trading cards: it matches broad layout and color cues but not the requested object or script. This example illustrates a localized-evidence failure behind the aggregate granularity gap; the corresponding frames and two additional failure modes are shown in Figure~\ref{fig:error-analysis-2} and Appendix~\ref{app:sec:error}.

\begin{figure}[t]
    \centering
    \includegraphics[width=\linewidth]{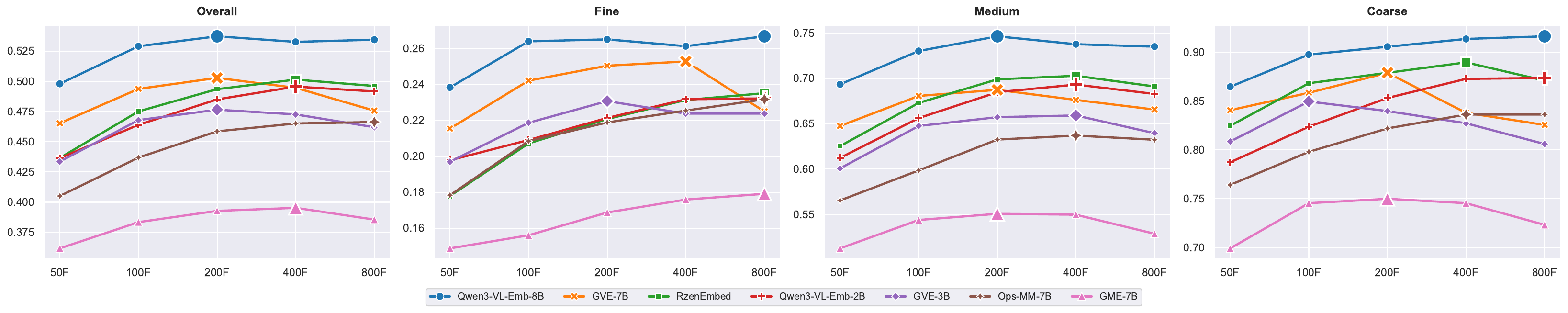}
    \caption{Test-time spatial scaling results at 32 frames per video. Sensitivity results under varying temporal densities are provided in the Appendix.}
    \label{fig:spatial_scaling_2}
\end{figure}

\begin{figure}[t]
    \centering
    \includegraphics[width=\linewidth]{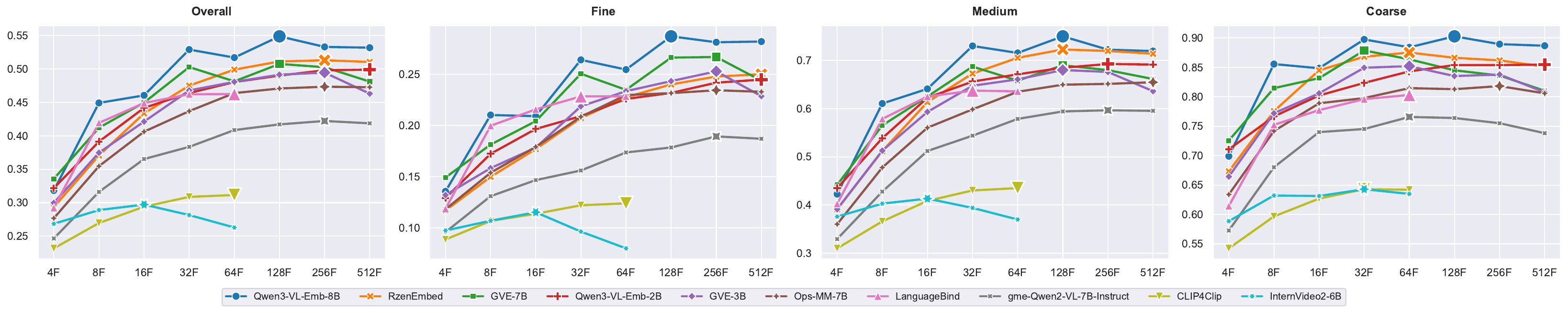}
    \caption{Test-time temporal scaling for the reported model--configuration pairs. Curves are model-dependent and sometimes non-monotonic; model coverage also differs across frame counts.}
    \label{fig:temporal_scaling}
\end{figure}

\begin{figure}[t]
    \centering
    \includegraphics[width=\linewidth]{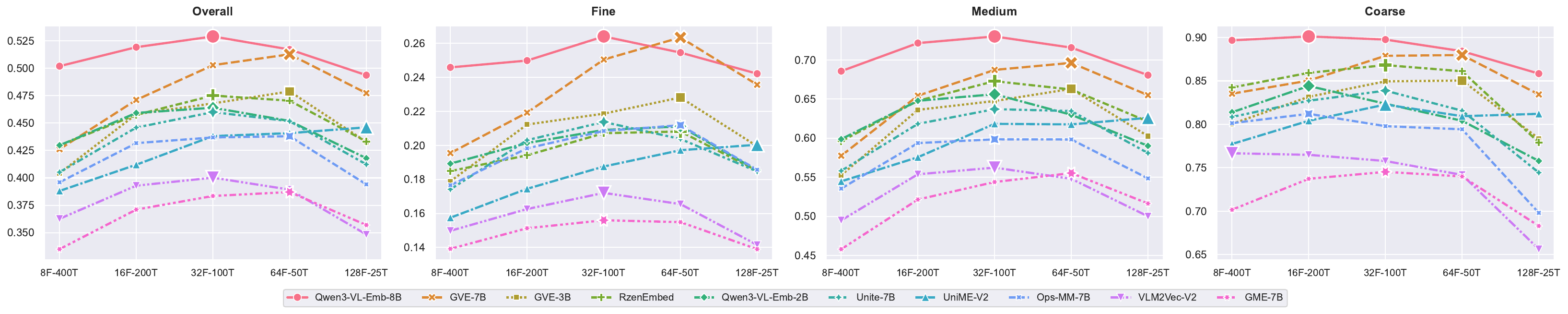}
    \caption{Retrieval performance under a fixed $3{,}200$-token budget. The best plotted allocation is model- and granularity-dependent; several models peak at more frames and fewer spatial tokens for FN than for CR.}
    \label{fig:tradeoff}
\end{figure}

\begin{table}[t]
\centering
\footnotesize
\caption{Training-time spatial scaling results at a fixed temporal density of 4 frames. Models trained at varying spatial resolutions ($T_{\text{train}} \in \{50, 100, 200, 400\}$) are evaluated across all spatial test configurations. Bold indicates the best result within each group.}
\label{tab:train_spatial_scaling_vast_4f}
\begin{tabular}{cccccccccccc}
\toprule
\multicolumn{2}{c}{Training} & \multicolumn{2}{c}{Testing} & \multicolumn{2}{c}{Overall} & \multicolumn{2}{c}{FN} & \multicolumn{2}{c}{MD} & \multicolumn{2}{c}{CR} \\
\cmidrule(lr){1-2}\cmidrule(lr){3-4}\cmidrule(lr){5-6}\cmidrule(lr){7-8}\cmidrule(lr){9-10}\cmidrule(lr){11-12}
Temporal & Spatial & Temporal & Spatial & R@1 & MRR & R@1 & MRR & R@1 & MRR & R@1 & MRR \\
\midrule
\multirow{4}{*}{4F} & 50T & \multirow{4}{*}{4F} & \multirow{4}{*}{50T}  & 0.1941 & 0.2679 & 0.0731 & 0.1226 & 0.2591 & 0.3509 & 0.4613 & 0.5710 \\
& 100T & & & 0.2019 & 0.2770 & 0.0797 & 0.1298 & 0.2677 & 0.3617 & 0.4711 & 0.5811 \\
& 200T & & & 0.2060 & 0.2820 & 0.0837 & 0.1346 & 0.2714 & 0.3671 & 0.4773 & 0.5865 \\
& 400T & & & \textbf{0.2096} & \textbf{0.2851} & \textbf{0.0865} & \textbf{0.1378} & \textbf{0.2740} & \textbf{0.3687} & \textbf{0.4880} & \textbf{0.5939} \\
\midrule
\multirow{4}{*}{4F} & 50T & \multirow{4}{*}{4F} & \multirow{4}{*}{100T} & 0.2243 & 0.3011 & 0.0865 & 0.1390 & 0.2996 & 0.3968 & 0.5236 & 0.6277 \\
& 100T & & & 0.2212 & 0.2979 & 0.0837 & 0.1375 & 0.2945 & 0.3901 & 0.5272 & 0.6299 \\
& 200T & & & 0.2384 & 0.3180 & 0.0922 & 0.1494 & 0.3182 & 0.4173 & 0.5565 & 0.6583 \\
& 400T & & & \textbf{0.2474} & \textbf{0.3262} & \textbf{0.0975} & \textbf{0.1558} & \textbf{0.3300} & \textbf{0.4267} & \textbf{0.5708} & \textbf{0.6696} \\
\midrule
\multirow{4}{*}{4F} & 50T & \multirow{4}{*}{4F} & \multirow{4}{*}{200T} & 0.2406 & 0.3168 & 0.0890 & 0.1420 & 0.3199 & 0.4178 & 0.5833 & 0.6764 \\
& 100T & & & 0.2425 & 0.3202 & 0.0922 & 0.1473 & 0.3197 & 0.4187 & 0.5877 & 0.6820 \\
& 200T & & & 0.2454 & 0.3230 & 0.0948 & 0.1500 & 0.3238 & 0.4220 & 0.5877 & 0.6834 \\
& 400T & & & \textbf{0.2581} & \textbf{0.3385} & \textbf{0.1031} & \textbf{0.1628} & \textbf{0.3440} & \textbf{0.4425} & \textbf{0.5913} & \textbf{0.6910} \\
\midrule
\multirow{4}{*}{4F} & 50T & \multirow{4}{*}{4F} & \multirow{4}{*}{400T} & 0.2503 & 0.3263 & 0.0926 & 0.1471 & 0.3353 & 0.4318 & \textbf{0.5975} & 0.6883 \\
& 100T & & & 0.2507 & 0.3285 & 0.0914 & 0.1501 & 0.3378 & 0.4332 & \textbf{0.5975} & 0.6898 \\
& 200T & & & 0.2561 & 0.3342 & \textbf{0.0984} & \textbf{0.1566} & 0.3431 & 0.4392 & 0.5966 & \textbf{0.6909} \\
& 400T & & & \textbf{0.2575} & \textbf{0.3359} & 0.0963 & 0.1563 & \textbf{0.3496} & \textbf{0.4442} & 0.5939 & 0.6889 \\
\bottomrule
\end{tabular}

\end{table}

\begin{table}[t]
\centering
\footnotesize
\caption{Training-time temporal scaling at 50 tokens per frame. Bold: best within each group. Reported Overall MRR for 4F training at 64F/128F testing differs from stratum-weighted recomputation by about 0.0003/0.0002.}
 \label{tab:train_temporal_scaling_internvid_50t}
\begin{tabular}{cccccccccccc}
\toprule
\multicolumn{2}{c}{Training} & \multicolumn{2}{c}{Testing} & \multicolumn{2}{c}{Overall} & \multicolumn{2}{c}{FN} & \multicolumn{2}{c}{MD} & \multicolumn{2}{c}{CR} \\
\cmidrule(lr){1-2}\cmidrule(lr){3-4}\cmidrule(lr){5-6}\cmidrule(lr){7-8}\cmidrule(lr){9-10}\cmidrule(lr){11-12}
Temporal & Spatial & Temporal & Spatial & R@1 & MRR & R@1 & MRR & R@1 & MRR & R@1 & MRR \\
\midrule
4F  & \multirow{4}{*}{50T} & \multirow{4}{*}{4F} & \multirow{4}{*}{50T} & 0.2076 & 0.2837 & 0.0841 & 0.1352 & \textbf{0.2706} & \textbf{0.3666} & 0.4924 & 0.6002 \\
8F  & & & & 0.2080 & 0.2842 & 0.0858 & 0.1374 & 0.2694 & 0.3654 & \textbf{0.4933} & \textbf{0.6004} \\
16F & & & & \textbf{0.2082} & \textbf{0.2854} & \textbf{0.0882} & \textbf{0.1396} & 0.2677 & 0.3659 & 0.4915 & 0.5987 \\
32F & & & & 0.1930 & 0.2687 & 0.0737 & 0.1261 & 0.2528 & 0.3466 & 0.4720 & 0.5792 \\
\midrule
4F  & \multirow{4}{*}{50T} & \multirow{4}{*}{8F} & \multirow{4}{*}{50T} & 0.2639 & 0.3515 & 0.1054 & 0.1694 & 0.3566 & 0.4669 & 0.5859 & 0.6892 \\
8F  & & & & \textbf{0.2741} & \textbf{0.3605} & \textbf{0.1143} & \textbf{0.1788} & \textbf{0.3667} & \textbf{0.4764} & \textbf{0.6020} & \textbf{0.6946} \\
16F & & & & 0.2486 & 0.3295 & 0.0992 & 0.1591 & 0.3281 & 0.4291 & 0.5815 & 0.6763 \\
32F & & & & 0.2390 & 0.3168 & 0.0982 & 0.1531 & 0.3117 & 0.4095 & 0.5610 & 0.6614 \\
\midrule
4F  & \multirow{4}{*}{50T} & \multirow{4}{*}{16F} & \multirow{4}{*}{50T} & 0.3165 & 0.4086 & 0.1207 & 0.1951 & 0.4464 & 0.5590 & 0.6581 & 0.7484 \\
8F  & & & & 0.3071 & 0.3941 & 0.1147 & 0.1839 & 0.4288 & 0.5363 & 0.6643 & 0.7501 \\
16F & & & & \textbf{0.3254} & \textbf{0.4136} & \textbf{0.1235} & \textbf{0.1972} & \textbf{0.4587} & \textbf{0.5648} & \textbf{0.6803} & \textbf{0.7628} \\
32F & & & & 0.3090 & 0.3987 & 0.1196 & 0.1903 & 0.4254 & 0.5385 & 0.6732 & 0.7560 \\
\midrule
4F  & \multirow{4}{*}{50T} & \multirow{4}{*}{32F} & \multirow{4}{*}{50T} & 0.3310 & 0.4196 & 0.1373 & 0.2088 & 0.4611 & 0.5678 & 0.6625 & 0.7559 \\
8F  & & & & 0.3556 & 0.4433 & 0.1432 & 0.2192 & 0.5017 & 0.6057 & 0.7070 & 0.7831 \\
16F & & & & 0.3574 & 0.4466 & \textbf{0.1466} & \textbf{0.2255} & 0.5034 & 0.6068 & 0.7026 & 0.7820 \\
32F & & & & \textbf{0.3596} & \textbf{0.4476} & 0.1456 & 0.2224 & \textbf{0.5075} & \textbf{0.6118} & \textbf{0.7115} & \textbf{0.7857} \\
\midrule
4F  & \multirow{4}{*}{50T} & \multirow{4}{*}{64F} & \multirow{4}{*}{50T} & 0.3829 & 0.4717 & 0.1655 & 0.2440 & 0.5328 & 0.6392 & \textbf{0.7409} & \textbf{0.8110} \\
8F  & & & & 0.3772 & 0.4640 & 0.1596 & 0.2375 & 0.5280 & 0.6294 & 0.7329 & 0.8031 \\
16F & & & & 0.3877 & 0.4746 & \textbf{0.1698} & \textbf{0.2488} & 0.5420 & 0.6421 & 0.7320 & 0.8026 \\
32F & & & & \textbf{0.3892} & \textbf{0.4769} & 0.1668 & 0.2472 & \textbf{0.5468} & \textbf{0.6472} & 0.7400 & \textbf{0.8110} \\
\midrule
4F  & \multirow{4}{*}{50T} & \multirow{4}{*}{128F} & \multirow{4}{*}{50T} & 0.4021 & 0.4900 & 0.1772 & 0.2604 & 0.5633 & 0.6626 & 0.7498 & 0.8174 \\
8F  & & & & 0.3941 & 0.4799 & 0.1698 & 0.2511 & 0.5538 & 0.6500 & 0.7453 & 0.8116 \\
16F & & & & 0.4058 & 0.4939 & 0.1806 & 0.2651 & \textbf{0.5681} & \textbf{0.6661} & 0.7507 & 0.8174 \\
32F & & & & \textbf{0.4078} & \textbf{0.4949} & \textbf{0.1859} & \textbf{0.2695} & 0.5666 & 0.6629 & \textbf{0.7516} & \textbf{0.8195} \\
\bottomrule
\end{tabular}
\end{table}

\begin{figure}[t]
    \centering
    \includegraphics[width=0.6\linewidth]{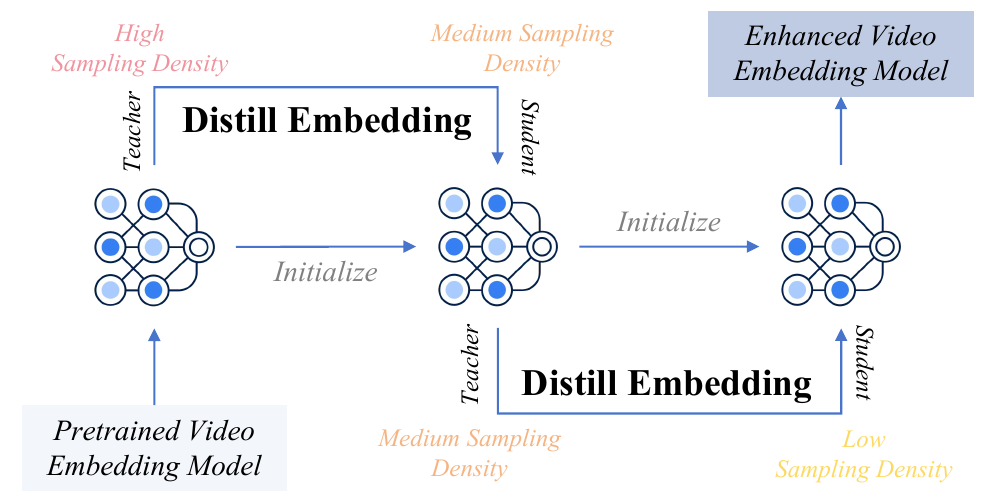}
    \caption{VEterfall progressively distills video embeddings across sparser input sampling configurations using the preceding checkpoint as the frozen teacher at each stage.}
    \label{fig:veterfall}
\end{figure}

\subsection{Test-Time Scaling}
\label{sec:test_time}

We examine how varying spatiotemporal sampling density at inference time affects retrieval performance, isolating spatial and temporal effects by fixing one dimension while varying the other.

\paragraph{Spatial Scaling.}
In the reported sweeps, the value of spatial resolution depends strongly on the available temporal context. For GVE-3B and GVE-7B, Appendix Figure~\ref{fig:spatial_scaling_1} shows Overall R@1 rising from 50T to 400T at 8 frames, whereas the 32- and 128-frame curves peak around 100--200T before declining. Figure~\ref{fig:spatial_scaling_2} shows similar saturation or reversal for several models at 32 frames. Spatial and temporal evidence are therefore complementary rather than independently additive in these settings: extra spatial detail is most useful when frames are scarce, while its marginal value diminishes as temporal coverage grows. The exact trajectory remains model-dependent.

\paragraph{Temporal Scaling.}
Temporal scaling is less uniform (Figure~\ref{fig:temporal_scaling}). Most plotted MLLM-based models improve substantially through 32--128 frames, indicating that they can exploit denser temporal evidence, but several curves saturate or oscillate thereafter. The CLIP-based results are mixed: InternVideo2-6B reverses after an intermediate-frame peak, whereas LanguageBind and CLIP4Clip improve over their available ranges. These trajectories suggest that how a model jointly processes or pools frames shapes its ability to benefit from temporal density, although the experiments do not isolate architecture as the cause.

\paragraph{Spatiotemporal Trade-off.}
Figure~\ref{fig:tradeoff} compares $(F,T) \in \{(8,400),(16,200),(32,100),(64,50),(128,25)\}$, each with $N_{\text{total}}=3{,}200$. The best tested allocation varies by model and granularity: for several models, FN peaks at more frames and fewer spatial tokens than CR, while other models share or nearly share the same optimum. A natural interpretation is that additional frames increase the chance that a brief target event is represented, whereas additional tokens per frame refine the evidence already sampled. The sweep therefore shows that equal-sized token budgets can carry different kinds of evidence. Because $F$ and $T$ change jointly, it identifies allocation preferences rather than a causal decomposition of the two axes.

\subsection{Training-Time Scaling}

Following the protocol of prior work~\citep{guo2025gve}, we use Qwen2.5-VL-Instruct-3B~\citep{bai2025qwen25vl} as the backbone and train it as a video embedding model with InfoNCE loss~\citep{oord2018representation} on 500K instances. We vary the training density $(F_{\text{train}}, T_{\text{train}})$ to examine how it shapes the learned embedding space. All results in this subsection use this single backbone and are reported as point estimates; they do not establish cross-backbone generality or seed-level uncertainty. This trained backbone is separate from the 23 off-the-shelf models in the baseline comparison.

\paragraph{Spatial Scaling: Resolution Robustness.}
Within this single-backbone table, increasing $T_{\text{train}}$ yields gains across most granularity levels and inference resolutions (Table~\ref{tab:train_spatial_scaling_vast_4f}). Models trained at $T_{\text{train}} = 400$ achieve the best Overall R@1 in all four test-time spatial groups. Even when evaluated at $T_{\text{test}} = 50$, the model trained at $T_{\text{train}} = 400$ outperforms the model trained directly at $T_{\text{train}} = 50$ ($+0.0155$ Overall R@1). We refer to this observed cross-density transfer as \textit{resolution robustness}: learning from spatially detailed inputs can improve embeddings even when fewer spatial tokens are available at inference. However, the trend is not strictly monotonic at all granularity levels: at $T_{\text{test}} = 400$, increasing $T_{\text{train}}$ from 200 to 400 yields only marginal overall gains ($+0.0014$ Overall R@1) while slightly degrading FN R@1 ($-0.0021$) and CR R@1 ($-0.0027$), suggesting diminishing returns at extreme spatial density.

\paragraph{Temporal Scaling: Frame-Count Anchoring.}
Temporal performance depends on the pairing of $F_{\text{train}}$ and $F_{\text{test}}$, a sensitivity we term \textit{frame-count anchoring}. Unlike spatial compression, changing the frame count changes which moments and temporal relations are presented to the model, so density mismatch alters the composition of the evidence rather than only its visual precision. We compare the two endpoint mismatches in Table~\ref{tab:train_temporal_scaling_internvid_50t} at $T=50$. For dense-train$\rightarrow$sparse-test, the 32F-trained model tested at 4F is compared with the matched 4F-trained model; the R@1 drops are $0.0104$ (FN), $0.0178$ (MD), $0.0204$ (CR), and $0.0146$ (Overall). For sparse-train$\rightarrow$dense-test, the 4F-trained model tested at 32F is compared with the matched 32F-trained model; the corresponding drops are $0.0083$, $0.0464$, $0.0490$, and $0.0286$. Mismatch therefore lowers performance in both directions, but dense-train$\rightarrow$sparse-test is larger only for FN, whereas sparse-train$\rightarrow$dense-test is larger for MD, CR, and Overall. This is not a universal directional asymmetry. Rather, in this endpoint comparison, FN is the only stratum for which removing frames at inference produces the larger mismatch penalty, motivating the fine-grained dense-to-sparse failure mode targeted by VEterfall. For example, at 4F test, FN R@1 is 0.0841, 0.0858, 0.0882, and 0.0737 for 4F, 8F, 16F, and 32F training, respectively: moderate density changes can transfer well, while the extreme mismatch is detrimental.

\section{VEterfall: Channeling Scaling Potential for Self-Enhancement of Video Embedding Models}

The training-density study reveals a distinction between spatial and temporal scaling: spatially dense training transfers across resolutions, whereas extreme dense-to-sparse frame mismatch can hurt fine-grained retrieval. Can a model learn to retain some of the benefit of richer observations without having to consume them at inference? We propose \textbf{Video Embedding Waterfall (VEterfall)}, a progressive dense-to-sparse self-distillation framework that propagates the model's own dense-input semantics through successively sparser input configurations, analogous to water descending through successive levels of a waterfall (Figure~\ref{fig:veterfall}). Rather than distilling a larger model into a smaller one, we distill a richer observation into a more economical observation using the same embedding architecture. In this way, the available observation budget becomes a source of supervision in its own right.

\begin{table}[t]
    \centering
    \small
    \caption{GVE-3B R@1 across VEterfall stages and evaluation densities. $\mathcal{V}^{(1)}$ and $\mathcal{V}^{(2)}$ target 8F-200T and 4F-100T, respectively; evaluating every checkpoint at all three densities also measures off-target transfer.}
    \label{tab:distillation}
    \begin{tabular}{llcccc}
        \toprule
        Setting & Model & Overall & FN & MD & CR \\
        \midrule
        \multirow{3}{*}{16F-400T} 
          & $\mathcal{V}^{(0)}$ & 0.447 & 0.202 & 0.622 & \textbf{0.829} \\
          & $\mathcal{V}^{(1)}$ & \underline{0.454} & \underline{0.212} & \underline{0.628} & \underline{0.826} \\
          & $\mathcal{V}^{(2)}$ & \textbf{0.456} & \textbf{0.215} & \textbf{0.630} & 0.819 \\
        \cmidrule(lr){1-6}
        \multirow{3}{*}{8F-200T} 
          & $\mathcal{V}^{(0)}$ & 0.369 & 0.148 & 0.508 & \textbf{0.782} \\
          & $\mathcal{V}^{(1)}$ & \underline{0.398} & \underline{0.182} & \underline{0.540} & \underline{0.780} \\
          & $\mathcal{V}^{(2)}$ & \textbf{0.402} & \textbf{0.188} & \textbf{0.543} & 0.777 \\
        \cmidrule(lr){1-6}
        \multirow{3}{*}{4F-100T} 
          & $\mathcal{V}^{(0)}$ & \underline{0.300} & \underline{0.132} & 0.391 & \underline{0.664} \\
          & $\mathcal{V}^{(1)}$ & \underline{0.300} & 0.130 & \underline{0.394} & \underline{0.664} \\
          & $\mathcal{V}^{(2)}$ & \textbf{0.325} & \textbf{0.158} & \textbf{0.423} & \textbf{0.667} \\
        \bottomrule
    \end{tabular}
\end{table}

\subsection{Method}

\paragraph{Single Dense-to-Sparse Distillation Step.}
The basic unit of VEterfall is a distillation step~\citep{hinton2015distilling} from a denser to a sparser input configuration, where density jointly denotes the number of sampled frames and spatial tokens retained per frame. A frozen teacher processes the high-density input, while a same-architecture student initialized from the pretrained checkpoint $\mathcal{V}^{(0)}$ (GVE-3B~\citep{guo2025gve}) processes the lower-density input. The student minimizes MSE to the teacher embedding together with an InfoNCE term~\citep{oord2018representation} ($\lambda{=}0.5$) on naturally paired InternVid video--text data. The two objectives play complementary roles: MSE transfers the dense-input video embedding, while InfoNCE maintains its alignment with text during density reduction. The method therefore uses paired contrastive data but no additional \benchmarkname labels.

\begin{table}[t]
    \centering
    \footnotesize
    \begin{minipage}{0.49\textwidth}
        \centering
        \caption{GVE-3B checkpoint comparison at fixed $T=200$ as frame count $F$ decreases.}
        \label{tab:frame_eff}
        \begin{tabular}{llcccc}
            \toprule
            Setting & Model & Overall & FN & MD & CR \\
            \midrule
            \multirow{2}{*}{16F-200T} 
              & $\mathcal{V}^{(0)}$ & \textbf{0.458} & \textbf{0.212} & \textbf{0.636} & \textbf{0.832} \\
              & $\mathcal{V}^{(1)}$ & 0.446 & 0.211 & 0.615 & 0.811 \\
            \cmidrule(lr){1-6}
            \multirow{2}{*}{8F-200T} 
              & $\mathcal{V}^{(0)}$ & 0.369 & 0.148 & 0.508 & \textbf{0.782} \\
              & $\mathcal{V}^{(1)}$ & \textbf{0.398} & \textbf{0.182} & \textbf{0.540} & 0.780 \\
            \cmidrule(lr){1-6}
            \multirow{2}{*}{4F-200T} 
              & $\mathcal{V}^{(0)}$ & 0.303 & 0.125 & 0.403 & 0.677 \\
              & $\mathcal{V}^{(1)}$ & \textbf{0.319} & \textbf{0.138} & \textbf{0.420} & \textbf{0.706} \\
            \bottomrule
        \end{tabular}
    \end{minipage}
    \hfill
    \begin{minipage}{0.49\textwidth}
        \centering
        \caption{GVE-3B checkpoint comparison at fixed $F=8$ across spatial-token budgets.}
        \label{tab:token_eff}
        \begin{tabular}{llcccc}
            \toprule
            Setting & Model & Overall & FN & MD & CR \\
            \midrule
            \multirow{2}{*}{8F-400T} 
              & $\mathcal{V}^{(0)}$ & 0.404 & 0.179 & 0.553 & \textbf{0.801} \\
              & $\mathcal{V}^{(1)}$ & \textbf{0.412} & \textbf{0.191} & \textbf{0.558} & 0.800 \\
            \cmidrule(lr){1-6}
            \multirow{2}{*}{8F-200T} 
              & $\mathcal{V}^{(0)}$ & 0.369 & 0.148 & 0.508 & \textbf{0.782} \\
              & $\mathcal{V}^{(1)}$ & \textbf{0.398} & \textbf{0.182} & \textbf{0.540} & 0.780 \\
            \cmidrule(lr){1-6}
            \multirow{2}{*}{8F-100T} 
              & $\mathcal{V}^{(0)}$ & 0.375 & 0.158 & 0.513 & \textbf{0.772} \\
              & $\mathcal{V}^{(1)}$ & \textbf{0.380} & \textbf{0.171} & \textbf{0.516} & 0.758 \\
            \bottomrule
        \end{tabular}
    \end{minipage}
\end{table}

\begin{table}[t]
    \centering
    \footnotesize
    \caption{GVE-3B R@1 point estimates for the contrastive-loss weight at 8F-200T.}
    \label{tab:lambda}
    \begin{tabular}{lcccc}
        \toprule
        $\lambda$ & Overall & FN & MD & CR \\
        \midrule
        0   & 0.396 & 0.178 & 0.537 & \textbf{0.782} \\
        0.5 & \textbf{0.398} & \textbf{0.182} & \textbf{0.540} & 0.780 \\
        \bottomrule
    \end{tabular}
\end{table}

\paragraph{$K$-Round Cascade.}
To bridge a large overall density gap without requiring the sparse student to match the densest representation in one jump, VEterfall chains $K$ distillation steps into a cascade. Each round targets a lower input density and then becomes the teacher for the next round:
$\mathcal{V}^{(k)} \;\xleftarrow{\;\text{distill}\;}\; \mathcal{V}^{(k-1)},\ k = 1, \dots, K.$
Here $\mathcal{V}^{(0)}$ is the pretrained video embedding model, and $K$ controls the granularity of the reduction schedule.

\paragraph{Instantiation.}
We set $K{=}2$. Starting from $\mathcal{V}^{(0)}$ at $(16\text{F},\,400\text{T})$, the first round produces $\mathcal{V}^{(1)}$ at $(8\text{F},\,200\text{T})$, and the second produces $\mathcal{V}^{(2)}$ at $(4\text{F},\,100\text{T})$. Across two rounds, the input token budget is reduced by $16\times$ without changing the inference architecture. Each round uses 100K naturally paired video--text examples from InternVid~\citep{wang2023internvid}.

\paragraph{Self-Improvement through Privileged Observations.}
A central insight of VEterfall is that a model does not need to become larger to become a more informative teacher. Given the same video, its high-density view can provide a richer semantic target than the view available under the student's deployment budget. The teacher and student therefore differ primarily in the evidence they can access, not the capacity of their embedding architecture. The dense-to-sparse MSE objective transfers this knowledge in representation space while the contrastive objective maintains the alignment with text. By progressively updating the teacher through the cascade, VEterfall channels the model's own representational competence toward its intended inference configuration.

This perspective suggests a broader opportunity for embedding models: instead of looking exclusively for knowledge in a stronger external model, one can also look for it in the same model operating under more favorable observation conditions. Other high-evidence and constrained views of the same input may offer similar opportunities for self-distillation. The goal is to transfer representational competence, not to reconstruct an event entirely absent from the student's observations.

\subsection{Experiments}

\paragraph{Main Results.}
Table~\ref{tab:distillation} separates performance at each stage's intended density from transfer to other densities. At the first-stage target of 8F-200T, $\mathcal{V}^{(1)}$ raises FN R@1 from $0.148$ to $0.182$; at the final 4F-100T target, $\mathcal{V}^{(2)}$ improves Overall/FN/MD/CR R@1 from $0.300/0.132/0.391/0.664$ to $0.325/0.158/0.423/0.667$. The final FN gain is $19.7\%$. The intermediate checkpoint obtains $0.130$ FN R@1 when evaluated at 4F-100T rather than at its own 8F-200T target. Thus the cascade improves retrieval at the intended density of each stage, even though the off-target trajectory at the final density is not monotonic. At the source 16F-400T density, the final checkpoint improves Overall, FN, and MD R@1 but reduces CR R@1 from $0.829$ to $0.819$. Together, the results demonstrate that a dense-input embedding model can serve as its own supervisory source for sparse-input retrieval at the tested operating points. The gains characterize the complete adaptation procedure, including the distillation and text-alignment objectives.

\paragraph{Frame-Efficiency.}
At fixed $T{=}200$, $\mathcal{V}^{(1)}$ improves all four R@1 metrics at 4F and improves Overall, FN, and MD at 8F, but all four metrics decline at 16F (Table~\ref{tab:frame_eff}). The benefit in this run is therefore concentrated at the lower frame budgets targeted by VEterfall.

\paragraph{Token-Efficiency.}
At fixed $F{=}8$, $\mathcal{V}^{(1)}$ improves Overall, FN, and MD R@1 at every reported spatial-token budget (Table~\ref{tab:token_eff}). CR R@1 decreases slightly at 400T and 200T and more clearly at 100T ($0.772$ to $0.758$), revealing a granularity-dependent trade-off rather than an across-the-board gain.

\paragraph{Ablation on Contrastive Learning.}
Table~\ref{tab:lambda} isolates the additional InfoNCE term at 8F-200T. Relative to MSE-only distillation ($\lambda{=}0$), $\lambda{=}0.5$ changes Overall/FN/MD R@1 from $0.396/0.178/0.537$ to $0.398/0.182/0.540$, while CR changes from $0.782$ to $0.780$. The incremental differences are small and, without repeated runs, should be treated as exploratory.

\section{Conclusion}

We introduced \benchmarkname to investigate the observational scaling of video embedding models across the temporal granularity spectrum of natural-language queries. The experiments reveal a persistent granularity gap and show that the value of an additional visual token depends on what it represents: more moments, more spatial detail, or a different balance between the two. Our training-density study further illustrates the distinction between resolution robustness and frame-count anchoring. These findings motivate VEterfall, which transforms scaling potential into a source of training supervision rather than relying exclusively on larger inference budgets. Its progressive dense-to-sparse self-distillation improves GVE-3B fine-grained R@1 by $19.7\%$ relative at the target sparse density. More broadly, VEterfall illustrates a representation-level direction for self-distillation in embeddings: an embedding model can use its own privileged observations to teach its constrained counterpart. Extending this principle beyond video, across observation budgets and modalities, offers an intriguing direction for future research.
\section*{Ethical Considerations}

The benchmark uses existing video and caption resources, and generated queries may inherit biases or inaccuracies from those resources and from the synthesis models. The retrieved visual material may include personal information or sensitive content. Any public distribution of benchmark artifacts should respect source usage conditions, privacy, and applicable rights. The reported counts and scores refer to the evaluated benchmark snapshot; any subsequent release-specific filtering should be separately documented. The human audit is limited to retained query--video pairs; it is not a comprehensive assessment of these risks. Further validity and artifact boundaries are discussed in Appendix~\ref{app:sec:validity}.

\section*{Acknowledgments}

Generative AI (ChatGPT) assisted with manuscript editing, related-work search, LaTeX formatting, and consistency checking. The authors are responsible for the correctness and originality of the manuscript. The experimental use of language models is described in Section~3.

%
%
\bibliographystyle{assets/plainnat}
\bibliography{references,references-public}

@inproceedings{lopezpaz2016privileged,
  author = {Lopez-Paz, David and Bottou, L{\'e}on and Sch{\"o}lkopf, Bernhard and Vapnik, Vladimir},
  title = {Unifying Distillation and Privileged Information},
  booktitle = {International Conference on Learning Representations (ICLR)},
  year = {2016},
  url = {https://arxiv.org/abs/1511.03643}
}

@inproceedings{zhao2026opsd,
  author = {Zhao, Siyan and Xie, Zhihui and Liu, Mengchen and Huang, Jing and Pang, Guan and Chen, Feiyu and Grover, Aditya},
  title = {Self-Distilled Reasoner: On-Policy Self-Distillation for Large Language Models},
  booktitle = {Proceedings of the 43rd International Conference on Machine Learning},
  series = {Proceedings of Machine Learning Research},
  volume = {306},
  pages = {162433--162448},
  year = {2026},
  publisher = {PMLR},
  url = {https://proceedings.mlr.press/v306/zhao26be.html}
}

@article{yang2024vript,
  title={Vript: A video is worth thousands of words},
  author={Yang, Dongjie and Huang, Suyuan and Lu, Chengqiang and Han, Xiaodong and Zhang, Haoxin and Gao, Yan and Hu, Yao and Zhao, Hai},
  journal={Advances in Neural Information Processing Systems},
  volume={37},
  pages={57240--57261},
  year={2024},
  doi={10.52202/079017-1824},
}

@article{qwen3embedding,
  title={Qwen3 Embedding: Advancing Text Embedding and Reranking Through Foundation Models},
  author={Zhang, Yanzhao and Li, Mingxin and Long, Dingkun and Zhang, Xin and Lin, Huan and Yang, Baosong and Xie, Pengjun and Yang, An and Liu, Dayiheng and Lin, Junyang and Huang, Fei and Zhou, Jingren},
  journal={arXiv preprint arXiv:2506.05176},
  year={2025},
  url={https://arxiv.org/abs/2506.05176},
}

@inproceedings{wang2023internvid,
  title={Internvid: A large-scale video-text dataset for multimodal understanding and generation},
  author={Wang, Yi and He, Yinan and Li, Yizhuo and Li, Kunchang and Yu, Jiashuo and Ma, Xin and Li, Xinhao and Chen, Guo and Chen, Xinyuan and Wang, Yaohui and Luo, Ping and Liu, Ziwei and Wang, Yali and Wang, Limin and Qiao, Yu},
  year={2024},
  booktitle={International Conference on Learning Representations},
  url={https://proceedings.iclr.cc/paper_files/paper/2024/hash/b7bfab38ed694b43e8c20c14f6c0e900-Abstract-Conference.html},
}

@inproceedings{xu2016msr,
  title={Msr-vtt: A large video description dataset for bridging video and language},
  author={Xu, Jun and Mei, Tao and Yao, Ting and Rui, Yong},
  booktitle={Proceedings of the IEEE conference on computer vision and pattern recognition},
  pages={5288--5296},
  year={2016},
  doi={10.1109/CVPR.2016.571},
}

@inproceedings{anne2017localizing,
  title={Localizing moments in video with natural language},
  author={Anne Hendricks, Lisa and Wang, Oliver and Shechtman, Eli and Sivic, Josef and Darrell, Trevor and Russell, Bryan},
  booktitle={Proceedings of the IEEE international conference on computer vision},
  pages={5803--5812},
  year={2017},
  doi={10.1109/ICCV.2017.618},
}

@article{luo2022clip4clip,
  title={Clip4clip: An empirical study of clip for end to end video clip retrieval and captioning},
  author={Luo, Huaishao and Ji, Lei and Zhong, Ming and Chen, Yang and Lei, Wen and Duan, Nan and Li, Tianrui},
  journal={Neurocomputing},
  volume={508},
  pages={293--304},
  year={2022},
  publisher={Elsevier},
  doi={10.1016/j.neucom.2022.07.028},
}

@misc{guo2025gve,
  title={Towards Universal Video Retrieval: Generalizing Video Embedding via Synthesized Multimodal Pyramid Curriculum}, 
  author={Zhuoning Guo and Mingxin Li and Yanzhao Zhang and Dingkun Long and Pengjun Xie and Xiaowen Chu},
  year={2025},
  eprint={2510.27571},
  archivePrefix={arXiv},
  primaryClass={cs.CV},
  url={https://arxiv.org/abs/2510.27571}, 
}

@inproceedings{guo2026gpu,
  title={GPU-accelerated Multi-relational Parallel Graph Retrieval for Web-scale Recommendations},
  author={Guo, Zhuoning and Chen, Guangxing and Gao, Qian and Liao, Xiaochao and Zheng, Jianjia and Shen, Lu and Liu, Hao},
  booktitle={Proceedings of the ACM Web Conference 2026},
  pages={7769--7778},
  year={2026}
}

@inproceedings{wang2024internvideo2,
  title={Internvideo2: Scaling foundation models for multimodal video understanding},
  author={Wang, Yi and Li, Kunchang and Li, Xinhao and Yu, Jiashuo and He, Yinan and Wang, Chenting and Chen, Guo and Pei, Baoqi and Yan, Ziang and Zheng, Rongkun and Xu, Jilan and Wang, Zun and Shi, Yansong and Jiang, Tianxiang and Li, Songze and Zhang, Hongjie and Huang, Yifei and Qiao, Yu and Wang, Yali and Wang, Limin},
  booktitle={European Conference on Computer Vision},
  pages={396--416},
  year={2024},
  organization={Springer},
  doi={10.1007/978-3-031-73013-9_23},
}

@article{qwen3vlembedding,
  title={Qwen3-VL-Embedding and Qwen3-VL-Reranker: A Unified Framework for State-of-the-Art Multimodal Retrieval and Ranking},
  author={Li, Mingxin and Zhang, Yanzhao and Long, Dingkun and Chen, Keqin and Song, Sibo and Bai, Shuai and Yang, Zhibo and Xie, Pengjun and Yang, An and Liu, Dayiheng and Zhou, Jingren and Lin, Junyang},
  journal={arXiv preprint arXiv:2601.04720},
  year={2026},
  url={https://arxiv.org/abs/2601.04720},
}

@inproceedings{lei2020tvr,
  title={Tvr: A large-scale dataset for video-subtitle moment retrieval},
  author={Lei, Jie and Yu, Licheng and Berg, Tamara L and Bansal, Mohit},
  booktitle={European Conference on Computer Vision},
  pages={447--463},
  year={2020},
  organization={Springer},
  doi={10.1007/978-3-030-58589-1_27},
}

@inproceedings{krishna2017dense,
  title={Dense-captioning events in videos},
  author={Krishna, Ranjay and Hata, Kenji and Ren, Frederic and Fei-Fei, Li and Carlos Niebles, Juan},
  booktitle={Proceedings of the IEEE international conference on computer vision},
  pages={706--715},
  year={2017},
  doi={10.1109/ICCV.2017.83},
}

@article{cai2025lovr,
  title={LoVR: A Benchmark for Long Video Retrieval in Multimodal Contexts},
  author={Cai, Qifeng and Liang, Hao and Dong, Hejun and Qiang, Meiyi and An, Ruichuan and Han, Zhaoyang and Zhu, Zhengzhou and Cui, Bin and Zhang, Wentao},
  journal={arXiv preprint arXiv:2505.13928},
  year={2025},
  url={https://arxiv.org/abs/2505.13928},
}

@article{blondel2008fast,
  title={Fast unfolding of communities in large networks},
  author={Blondel, Vincent D and Guillaume, Jean-Loup and Lambiotte, Renaud and Lefebvre, Etienne},
  journal={Journal of statistical mechanics: theory and experiment},
  volume={2008},
  number={10},
  pages={P10008},
  year={2008},
  publisher={IOP Publishing},
  doi={10.1088/1742-5468/2008/10/P10008},
}

@article{oord2018representation,
  title={Representation learning with contrastive predictive coding},
  author={Oord, Aaron van den and Li, Yazhe and Vinyals, Oriol},
  journal={arXiv preprint arXiv:1807.03748},
  year={2018},
  url={https://arxiv.org/abs/1807.03748},
}

@article{bai2025qwen25vl,
  title={{Qwen2.5-VL} Technical Report},
  author={Bai, Shuai and Chen, Keqin and Liu, Xuejing and Wang, Jialin and Ge, Wenbin and Song, Sibo and Dang, Kai and Wang, Peng and Wang, Shijie and Tang, Jun and others},
  journal={arXiv preprint arXiv:2502.13923},
  year={2025},
  url={https://arxiv.org/abs/2502.13923},
}

@inproceedings{wang2024videoclip,
  title={{VideoCLIP-XL}: Advancing Long Description Understanding for Video {CLIP} Models},
  author={Wang, Jiapeng and Wang, Chengyu and Huang, Kunzhe and Huang, Jun and Jin, Lianwen},
  year={2024},
  booktitle={Proceedings of the 2024 Conference on Empirical Methods in Natural Language Processing},
  pages={16061--16075},
  doi={10.18653/v1/2024.emnlp-main.898},
  url={https://aclanthology.org/2024.emnlp-main.898/},
}

@inproceedings{zhu2024languagebind,
  title={LanguageBind: Extending Video-Language Pretraining to N-modality by Language-based Semantic Alignment},
  author={Zhu, Bin and Lin, Bin and Ning, Munan and Yan, Yang and Cui, Jiaxi and Wang, HongFa and Pang, Yatian and Jiang, Wenhao and Zhang, Junwu and Li, Zongwei and Zhang, Wancai and Li, Zhifeng and Liu, Wei and Yuan, Li},
  booktitle={The Twelfth International Conference on Learning Representations},
  year={2024},
  url={https://proceedings.iclr.cc/paper_files/paper/2024/hash/2862ccf01e3843c81623b246895bcc45-Abstract-Conference.html},
}

@InProceedings{Zhang_2025_CVPR,
    author    = {Zhang, Xin and Zhang, Yanzhao and Xie, Wen and Li, Mingxin and Dai, Ziqi and Long, Dingkun and Xie, Pengjun and Zhang, Meishan and Li, Wenjie and Zhang, Min},
    title     = {Bridging Modalities: Improving Universal Multimodal Retrieval by Multimodal Large Language Models},
    booktitle = {Proceedings of the IEEE/CVF Conference on Computer Vision and Pattern Recognition (CVPR)},
    month     = {June},
    year      = {2025},
    pages     = {9274-9285},
  doi={10.1109/CVPR52734.2025.00866},
}

@article{kong2025modality,
  title={Modality curation: Building universal embeddings for advanced multimodal information retrieval},
  author={Kong, Fanheng and Zhang, Jingyuan and Liu, Yahui and Zhang, Hongzhi and Feng, Shi and Yang, Xiaocui and Wang, Daling and Tian, Yu and Wang, Qi and Zhang, Fuzheng and Zhou, Guorui},
  journal={arXiv preprint arXiv:2505.19650},
  year={2025},
  url={https://arxiv.org/abs/2505.19650},
}

@article{meng2025vlm2vec,
  title={VLM2Vec-V2: Advancing Multimodal Embedding for Videos, Images, and Visual Documents},
  author={Meng, Rui and Jiang, Ziyan and Liu, Ye and Su, Mingyi and Yang, Xinyi and Fu, Yuepeng and Qin, Can and Thirukovalluru, Raghuveer and Zhang, Xuan and Chen, Zeyuan and Xu, Ran and Xiong, Caiming and Zhou, Yingbo and Chen, Wenhu and Yavuz, Semih},
  journal={Transactions on Machine Learning Research},
  year={2026},
  url={https://openreview.net/forum?id=TpU38jbKIJ},
}

@inproceedings{gu2025unime,
  title={{UniME-V2}: {MLLM}-as-a-Judge for Universal Multimodal Embedding Learning},
  author={Gu, Tiancheng and Yang, Kaicheng and Zhang, Kaichen and An, Xiang and Feng, Ziyong and Zhang, Yueyi and Cai, Weidong and Deng, Jiankang and Bing, Lidong},
  year={2026},
  booktitle={Proceedings of the AAAI Conference on Artificial Intelligence},
  doi={10.1609/AAAI.V40I26.39284},
}

@inproceedings{li2026umarvel,
    title={U-{MARVEL}: Unveiling Key Factors for Universal Multimodal Retrieval via Embedding Learning with {MLLM}s},
    author={Xiaojie Li and Chu Li and Shi-Zhe Chen and Xi Chen},
    booktitle={The Fourteenth International Conference on Learning Representations},
    year={2026},
  url={https://proceedings.iclr.cc/paper_files/paper/2026/hash/c50c42f853db0f1f5b4195358b6d97de-Abstract-Conference.html},
}

@inproceedings{liu2025lamra,
  title={Lamra: Large multimodal model as your advanced retrieval assistant},
  author={Liu, Yikun and Zhang, Yajie and Cai, Jiayin and Jiang, Xiaolong and Hu, Yao and Yao, Jiangchao and Wang, Yanfeng and Xie, Weidi},
  booktitle={Proceedings of the Computer Vision and Pattern Recognition Conference},
  pages={4015--4025},
  year={2025},
  doi={10.1109/CVPR52734.2025.00380},
}

@inproceedings{thirukovalluru2025breaking,
  title={Breaking the Batch Barrier (B3) of Contrastive Learning via Smart Batch Mining},
  author={Thirukovalluru, Raghuveer and Meng, Rui and Liu, Ye and Karthikeyan K and Su, Mingyi and Nie, Ping and Yavuz, Semih and Zhou, Yingbo and Chen, Wenhu and Dhingra, Bhuwan},
  year={2025},
  booktitle={Advances in Neural Information Processing Systems},
  doi={10.52202/085713-0784},
}

@inproceedings{zhou2024megapairs,
  title={{MegaPairs}: Massive Data Synthesis for Universal Multimodal Retrieval},
  author={Zhou, Junjie and Xiong, Yongping and Liu, Zheng and Liu, Ze and Xiao, Shitao and Wang, Yueze and Zhao, Bo and Zhang, Chen Jason and Lian, Defu},
  year={2025},
  booktitle={Proceedings of the 63rd Annual Meeting of the Association for Computational Linguistics (Volume 1: Long Papers)},
  pages={19076--19095},
  doi={10.18653/v1/2025.acl-long.935},
  url={https://aclanthology.org/2025.acl-long.935/},
}

@article{jian2025rzenembed,
  title={RzenEmbed: Towards Comprehensive Multimodal Retrieval},
  author={Jian, Weijian and Zhang, Yajun and Liang, Dawei and Xie, Chunyu and He, Yixiao and Leng, Dawei and Yin, Yuhui},
  journal={arXiv preprint arXiv:2510.27350},
  year={2025},
  url={https://arxiv.org/abs/2510.27350},
}

@misc{ops,
  title        = {OpenSearch-AI/Ops-MM-embedding-v1-7B},
  author       = {{OpenSearch-AI}},
  year         = {2025},
  url         ={https://huggingface.co/OpenSearch-AI/Ops-MM-embedding-v1-7B},
}

@article{zhu2025dynamic,
  title={Dynamic Reflections: Probing Video Representations with Text Alignment},
  author={Zhu, Tyler and Han, Tengda and Guibas, Leonidas and P{\u{a}}tr{\u{a}}ucean, Viorica and Ovsjanikov, Maks},
  journal={arXiv preprint arXiv:2511.02767},
  year={2025},
  url={https://arxiv.org/abs/2511.02767},
}

@inproceedings{chai2024auroracap,
  title={{AuroraCap}: Efficient, Performant Video Detailed Captioning and a New Benchmark},
  author={Chai, Wenhao and Song, Enxin and Du, Yilun and Meng, Chenlin and Madhavan, Vashisht and Bar-Tal, Omer and Hwang, Jenq-Neng and Xie, Saining and Manning, Christopher D},
  year={2025},
  booktitle={International Conference on Learning Representations},
  url={https://proceedings.iclr.cc/paper_files/paper/2025/hash/2aebc17b683792a17dd4a24fcb038ba6-Abstract-Conference.html},
}

@article{yang2025qwen3,
  title={Qwen3 technical report},
  author={Yang, An and Li, Anfeng and Yang, Baosong and Zhang, Beichen and Hui, Binyuan and Zheng, Bo and Yu, Bowen and Gao, Chang and Huang, Chengen and Lv, Chenxu and others},
  journal={arXiv preprint arXiv:2505.09388},
  year={2025},
  url={https://arxiv.org/abs/2505.09388},
}

@inproceedings{gorti2022x,
  title={{X-Pool}: Cross-Modal Language-Video Attention for Text-Video Retrieval},
  author={Gorti, Satya Krishna and Vouitsis, No{\"e}l and Ma, Junwei and Golestan, Keyvan and Volkovs, Maksims and Garg, Animesh and Yu, Guangwei},
  booktitle={Proceedings of the IEEE/CVF conference on computer vision and pattern recognition},
  pages={5006--5015},
  year={2022},
  doi={10.1109/CVPR52688.2022.00495},
}

@article{wang2025cross,
  title={Cross-modal retrieval: a systematic review of methods and future directions},
  author={Wang, Tianshi and Li, Fengling and Zhu, Lei and Li, Jingjing and Zhang, Zheng and Shen, Heng Tao},
  journal={Proceedings of the IEEE},
  volume={112},
  number={11},
  pages={1716--1754},
  year={2025},
  publisher={IEEE},
  doi={10.1109/JPROC.2024.3525147},
}

@inproceedings{henschel2025streamingt2v,
  title={Streamingt2v: Consistent, dynamic, and extendable long video generation from text},
  author={Henschel, Roberto and Khachatryan, Levon and Hayrapetyan, Daniil and Poghosyan, Hayk and Tadevosyan, Vahram and Wang, Zhangyang and Navasardyan, Shant and Shi, Humphrey},
  booktitle={Proceedings of the Computer Vision and Pattern Recognition Conference},
  pages={2568--2577},
  year={2025},
  doi={10.1109/CVPR52734.2025.00245},
}

@inproceedings{weng2024longvlm,
  title={Longvlm: Efficient long video understanding via large language models},
  author={Weng, Yuetian and Han, Mingfei and He, Haoyu and Chang, Xiaojun and Zhuang, Bohan},
  booktitle={European Conference on Computer Vision},
  pages={453--470},
  year={2024},
  organization={Springer},
  url={https://eccv2024.ecva.net//virtual/2024/poster/1989},
}

@article{xiao2022video,
	author = {Xiao, Junbin and Yao, Angela and Liu, Zhiyuan and Li, Yicong and Ji, Wei and Chua, Tat-Seng},
	doi = {10.1609/aaai.v36i3.20184},
	journal = {Proceedings of the AAAI Conference on Artificial Intelligence},
	month = {Jun.},
	number = {3},
	pages = {2804-2812},
	title = {Video as Conditional Graph Hierarchy for Multi-Granular Question Answering},
	url = {https://ojs.aaai.org/index.php/AAAI/article/view/20184},
	volume = {36},
	year = {2022}
}

@inproceedings{chen2023joint,
  title={Joint searching and grounding: Multi-granularity video content retrieval},
  author={Chen, Zhiguo and Jiang, Xun and Xu, Xing and Cao, Zuo and Mo, Yijun and Shen, Heng Tao},
  booktitle={Proceedings of the 31st ACM International Conference on Multimedia},
  pages={975--983},
  year={2023},
  doi={10.1145/3581783.3612349},
}

@article{hu2022mmsampler,
  title={mmSampler: Efficient frame sampler for multimodal video retrieval},
  author={Hu, Zhiming and Ye, Ning and Mohomed, Iqbal},
  journal={Proceedings of Machine Learning and Systems},
  volume={4},
  pages={153--171},
  year={2022},
  url={https://proceedings.mlsys.org/paper_files/paper/2022/hash/d59a1dc497cf2773637256f50f492723-Abstract.html},
}

@inproceedings{dong2022partially,
  title={Partially relevant video retrieval},
  author={Dong, Jianfeng and Chen, Xianke and Zhang, Minsong and Yang, Xun and Chen, Shujie and Li, Xirong and Wang, Xun},
  booktitle={Proceedings of the 30th ACM International Conference on Multimedia},
  pages={246--257},
  year={2022},
  doi={10.1145/3503161.3547976},
}

@article{hinton2015distilling,
  title={Distilling the knowledge in a neural network},
  author={Hinton, Geoffrey and Vinyals, Oriol and Dean, Jeff},
  journal={arXiv preprint arXiv:1503.02531},
  year={2015},
  url={https://arxiv.org/abs/1503.02531},
}

@inproceedings{yuan2025momentseeker,
  title={MomentSeeker: A Task-Oriented Benchmark For Long-Video Moment Retrieval},
  author={Yuan, Huaying and Ni, Jian and Liu, Zheng and Wang, Yueze and Zhou, Junjie and Liang, Zhengyang and Zhao, Bo and Cao, Zhao and Wen, Ji-Rong and Dou, Zhicheng},
  booktitle={Advances in Neural Information Processing Systems, Datasets and Benchmarks Track},
  year={2025},
  doi={10.52202/085713-0934},
}

@inproceedings{feng2025muvr,
  title={{MUVR}: A Multi-Modal Untrimmed Video Retrieval Benchmark with Multi-Level Visual Correspondence},
  author={Feng, Yue and Hu, Jinwei and Lu, Qijia and Niu, Jiawei and Tan, Li and Yuan, Shuo and Yan, Ziyi and Jia, Yizhen and He, Qingzhi and Ge, Shiping and Chen, Ethan and Li, Wentong and Wang, Limin and Qin, Jie},
  booktitle={Advances in Neural Information Processing Systems, Datasets and Benchmarks Track},
  year={2025},
  doi={10.52202/085713-0993},
}

@inproceedings{dong2023dual,
  title={Dual Learning with Dynamic Knowledge Distillation for Partially Relevant Video Retrieval},
  author={Dong, Jianfeng and Zhang, Minsong and Zhang, Zheng and Chen, Xianke and Liu, Daizong and Qu, Xiaoye and Wang, Xun and Liu, Baolong},
  booktitle={Proceedings of the IEEE/CVF International Conference on Computer Vision},
  year={2023},
  doi={10.1109/ICCV51070.2023.01038},
}

@inproceedings{mirzadeh2020teacher,
  title={Improved Knowledge Distillation via Teacher Assistant},
  author={Mirzadeh, Seyed Iman and Farajtabar, Mehrdad and Li, Ang and Levine, Nir and Matsukawa, Akihiro and Ghasemzadeh, Hassan},
  booktitle={Proceedings of the AAAI Conference on Artificial Intelligence},
  year={2020},
  doi={10.1609/AAAI.V34I04.5963},
}

@inproceedings{bhardwaj2018seen,
  title={I Have Seen Enough: A Teacher Student Network for Video Classification Using Fewer Frames},
  author={Bhardwaj, Shweta and Khapra, Mitesh M.},
  year={2018},
  booktitle={Proceedings of the IEEE Conference on Computer Vision and Pattern Recognition Workshops},
  url={https://openaccess.thecvf.com/content_cvpr_2018_workshops/papers/w19/Bhardwaj_I_Have_Seen_CVPR_2018_paper.pdf},
}

@inproceedings{reddy2025videocolbert,
  title={Video-{ColBERT}: Contextualized Late Interaction for Text-to-Video Retrieval},
  author={Reddy, Arun and Martin, Alexander and Yang, Eugene and Yates, Andrew and Sanders, Kate and Murray, Kenton and Kriz, Reno and de Melo, Celso M. and Van Durme, Benjamin and Chellappa, Rama},
  booktitle={Proceedings of the IEEE/CVF Conference on Computer Vision and Pattern Recognition},
  year={2025},
  doi={10.1109/CVPR52734.2025.01834},
}

@inproceedings{beyer2023flexivit,
  title={{FlexiViT}: One Model for All Patch Sizes},
  author={Beyer, Lucas and Izmailov, Pavel and Kolesnikov, Alexander and Caron, Mathilde and Kornblith, Simon and Zhai, Xiaohua and Minderer, Matthias and Tschannen, Michael and Alabdulmohsin, Ibrahim and Pavetic, Filip},
  booktitle={Proceedings of the IEEE/CVF Conference on Computer Vision and Pattern Recognition},
  year={2023},
  doi={10.1109/CVPR52729.2023.01393},
}

@inproceedings{cai2025matryoshka,
  title={Matryoshka Multimodal Models},
  author={Cai, Mu and Yang, Jianwei and Gao, Jianfeng and Lee, Yong Jae},
  booktitle={International Conference on Learning Representations},
  year={2025},
  url={https://proceedings.iclr.cc/paper_files/paper/2025/hash/722fcbc1a6667f2075d75ea79a1b3552-Abstract-Conference.html},
}

@inproceedings{liang2026lovr,
  title={{LoVR}: A Benchmark for Long Video Retrieval in Multimodal Contexts},
  author={Liang, Hao and Cai, Qifeng and Han, Zhaoyang and Dong, Hejun and Qiang, Meiyi and An, Ruichuan and Xu, Quanqing and Cui, Bin and Zhang, Wentao},
  booktitle={Proceedings of the ACM Web Conference 2026},
  pages={1911--1922},
  year={2026},
  publisher={ACM},
  doi={10.1145/3774904.3792099},
  url={https://doi.org/10.1145/3774904.3792099},
}

\clearpage
\appendix
\section{Appendix}

\startcontents
\printcontents{}{1}{\subsection*{Content}}

\begin{table}[t]
\centering
\small
\caption{Section correspondence between the supplementary and the main paper.}
\label{app:tab:toc}
\begin{tabular}{lll}
\toprule
\textbf{Supp.\ Section} & \textbf{Content} & \textbf{Main Paper} \\
\midrule
\S\ref{app:sec:error}       & Error analysis \& case studies       & \S4.2 \\
\S\ref{app:sec:validity}    & Validity and artifact scope           & \S3--5 \\
\S\ref{app:baseline_details} & Baseline model details             & \S4.1 \\
\S\ref{app:sec:32f}         & Baseline results at 32 frames        & \S4.2 \\
\S\ref{app:sec:scaling}     & Additional scaling analyses          & \S4.3--4.4 \\
\S\ref{app:sec:prompts}     & LLM prompts used in the pipeline     & \S3.2 \\
\bottomrule
\end{tabular}
\end{table}
\subsection{Benchmark}\label{app:benchmark_statistics}

\subsubsection{Validity and Artifact Scope}\label{app:sec:validity}

\paragraph{Construction and annotation boundaries.}
\benchmarkname inherits Vript videos and GPT-4V clip captions. It uses Qwen3-Embedding-8B to relate caption text and Qwen3-32B for query synthesis, so its construction is caption mediated. The central granularity comparisons are made within each evaluated model rather than inferred from Qwen-versus-non-Qwen ranking differences. This design does not eliminate possible construction-model effects on queries, strata, absolute scores, or rankings. The 240-pair audit provides retained-sample evidence for correctness, coverage, ambiguity, and non-visual leakage. It does not estimate dataset-wide recall or validate inherited captions against source video pixels. Further validation should test threshold sensitivity, continuity strata, alternative construction models, source-caption quality, and independently collected moment-level annotations.

\paragraph{Experimental boundaries.}
The model panel is a fixed set of evaluated checkpoints. Training-time density scaling uses one Qwen2.5-VL-Instruct-3B backbone, and VEterfall uses GVE-3B with single-run point estimates. Generalization to other checkpoints remains untested. An update-matched direct dense-to-sparse distillation baseline, an InfoNCE-only adaptation control, a simple multi-resolution baseline, multi-seed variance, and cross-model transfer are not reported; the independent effect of the progressive schedule therefore remains open. Spatial-token counts are encoder-dependent and are not a homogeneous compute or resolution control across backbones. These constraints limit the training-time results to exploratory single-backbone observations and the reported VEterfall instantiation to a GVE-3B sparse-regime case study.

\paragraph{Artifact availability.}
The present artifact includes the LLM prompts in Appendix~\ref{app:sec:prompts}, aggregate tables, and rendered figures. It does not currently provide a public release of the \benchmarkname dataset, construction or evaluation code, pipeline configurations, an item-level candidate-to-query manifest, raw per-query outputs, plot source arrays, or checkpoints. We therefore make no current release or full-reproducibility claim for those materials.

\begin{figure}[t]
    \centering
    \includegraphics[width=\linewidth]{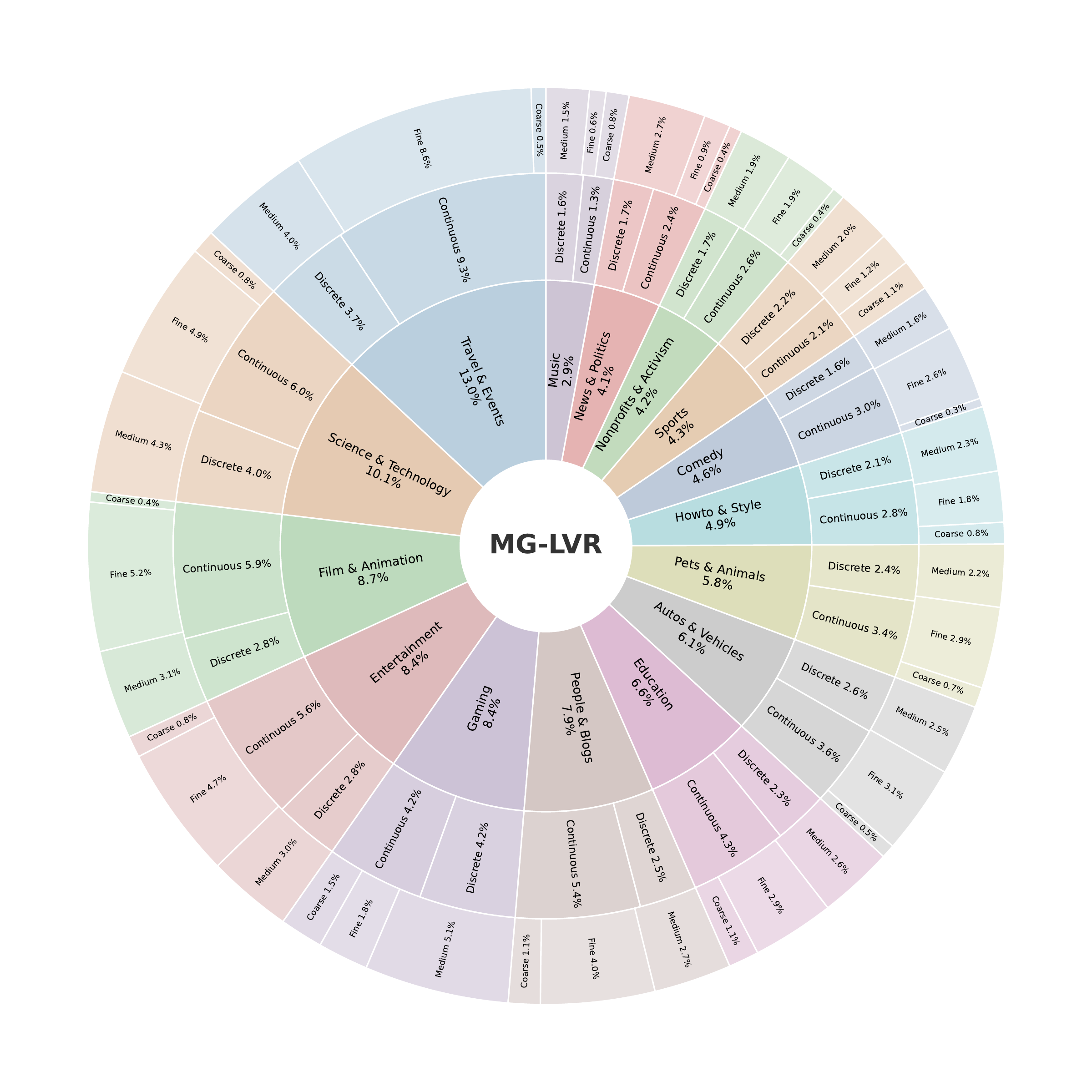}
    \caption{Distribution of video content domains, temporal granularity levels, and continuity categories in the \benchmarkname corpus.}
    \label{fig:pie_chart_category_granularity_continuity}
\end{figure}

\paragraph{Benchmark Statistics.}
Figure~\ref{fig:pie_chart_category_granularity_continuity} details the distribution of the \benchmarkname corpus across video content domains, temporal granularity levels, and continuity categories. The corpus spans diverse visual domains, with all three granularity levels and both single-clip and multi-clip evidence structures represented.
\subsubsection{Error Analysis}\label{app:sec:error}
\begin{figure}[t]
    \centering
    \includegraphics[width=\linewidth]{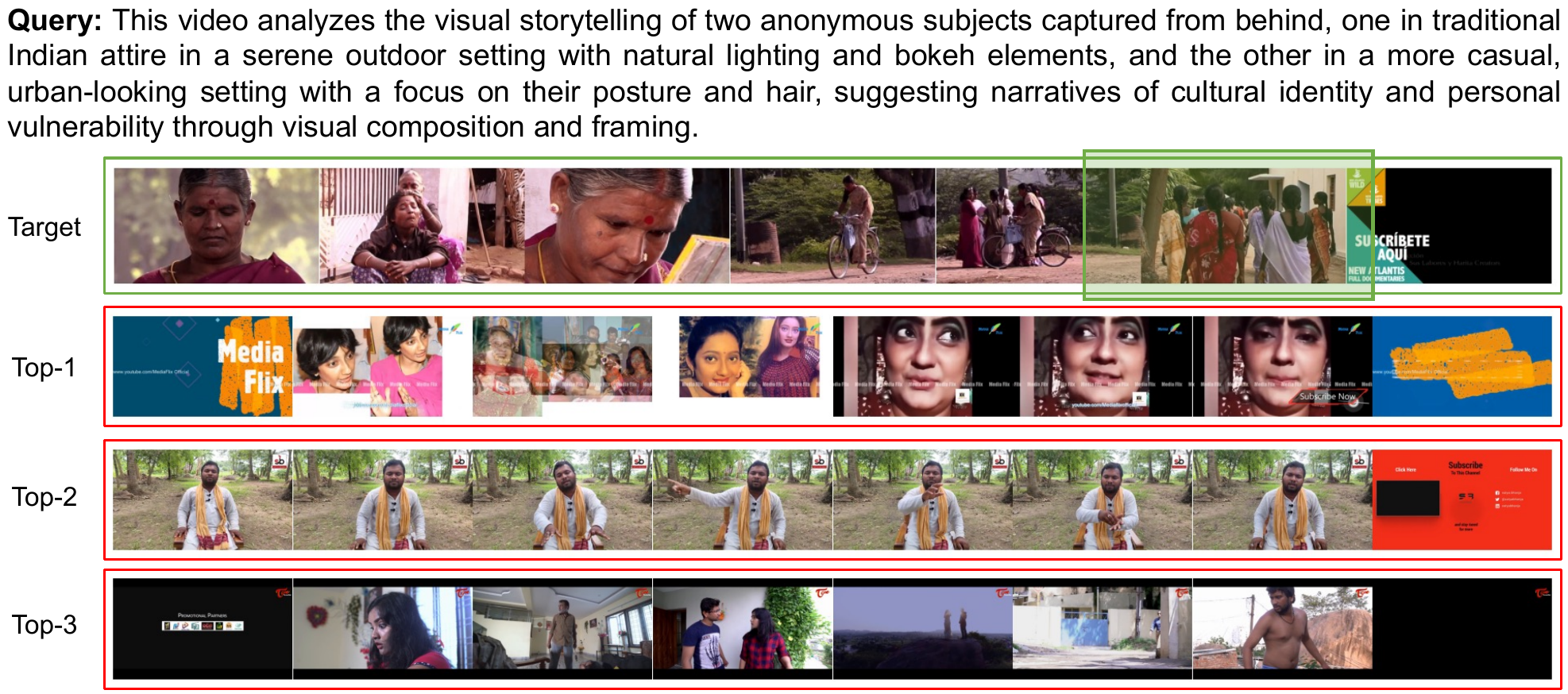}
    \caption{Example of Error Type: \textit{Degradation on Long Continuous Temporal Segments}}
    \label{fig:error-analysis-1}
\end{figure}

\begin{figure}[t]
    \centering
    \includegraphics[width=\linewidth]{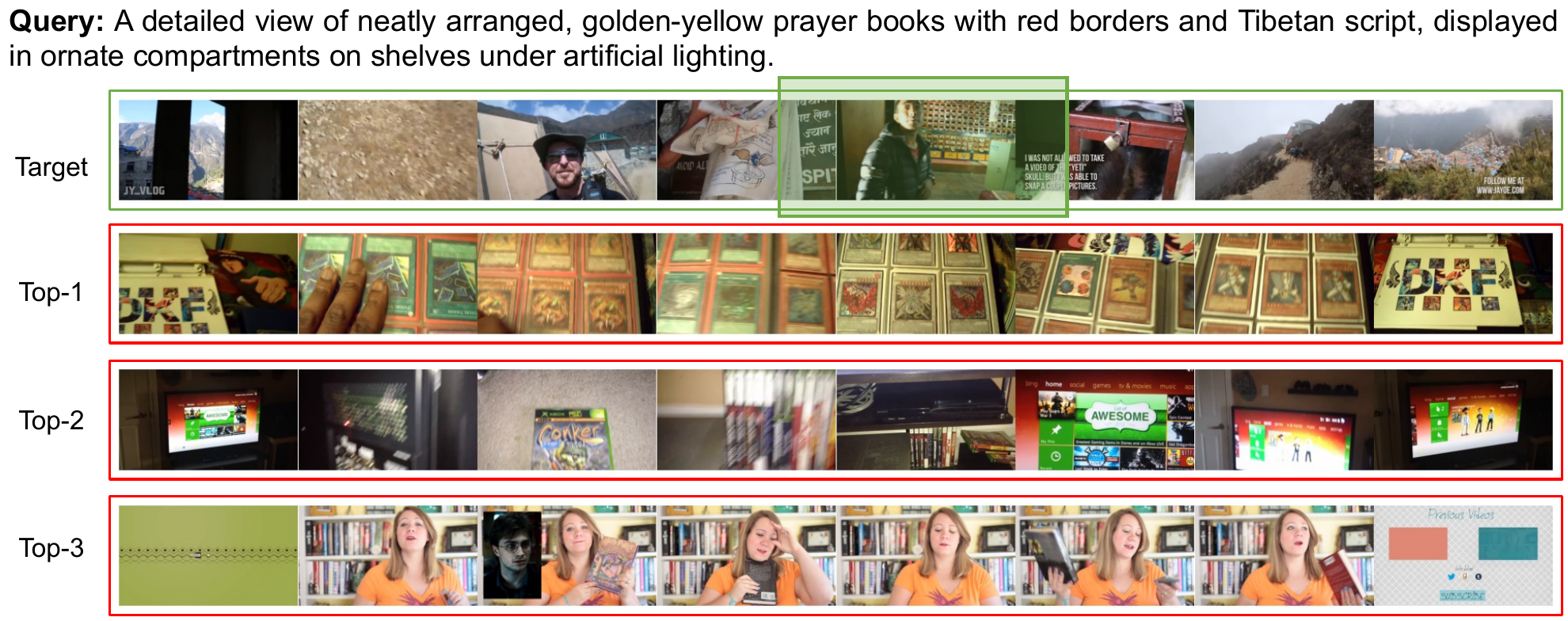}
    \caption{Example of Error Type: \textit{Failure in Fine-Grained Temporal Retrieval}}
    \label{fig:error-analysis-2}
\end{figure}

\begin{figure}[t]
    \centering
    \includegraphics[width=\linewidth]{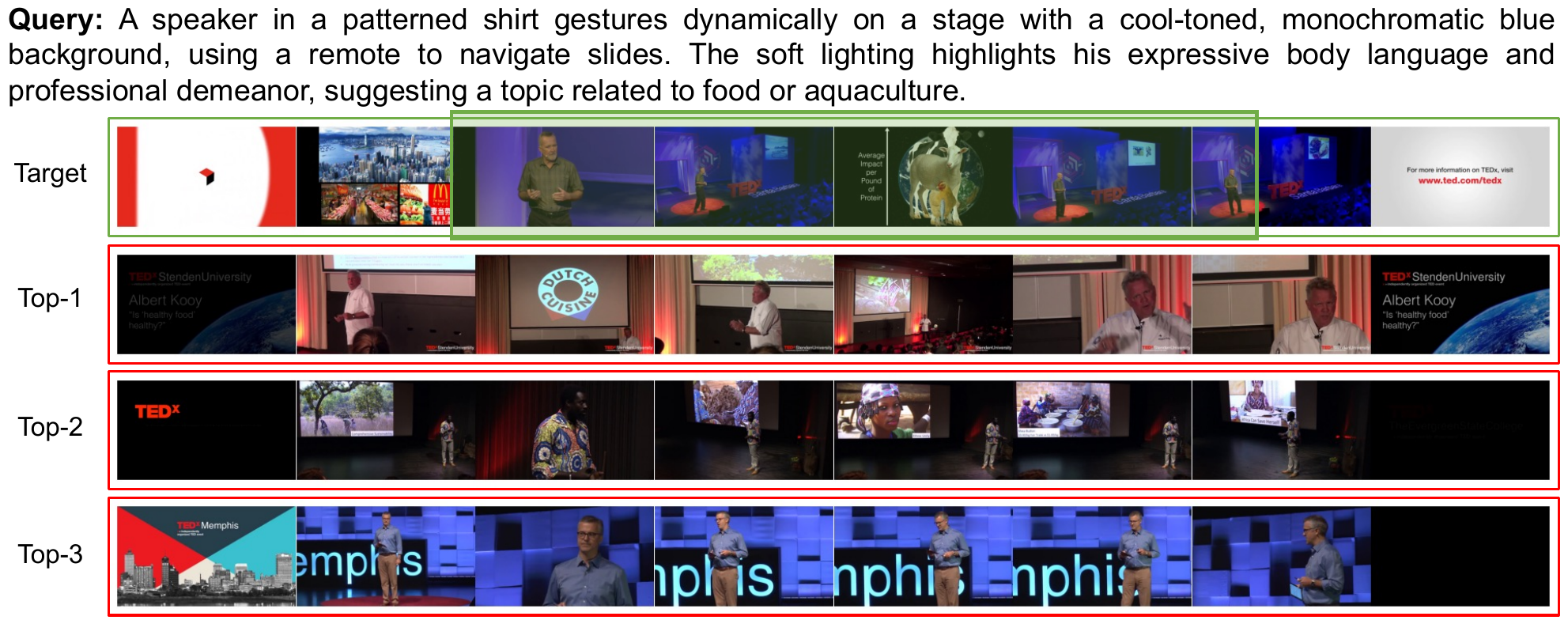}
    \caption{Example of Error Type: \textit{Incomplete Satisfaction of Semantic Constraints}}
    \label{fig:error-analysis-3}
\end{figure}

Our error analysis identifies three representative failure modes, which we illustrate below with detailed case studies.
(1) \textbf{Degradation on Long Temporal Segments}: As shown in Figure~\ref{fig:error-analysis-1}, the evaluated model fails on a long, continuous event. A likely contributor is its fixed frame budget (e.g., 16 frames), which may not preserve evidence spanning multiple clips; this example does not isolate the cause.
(2) \textbf{Failure in Fine-Grained Temporal Retrieval}: As shown in Figure~\ref{fig:error-analysis-2}, this failure occurs when the target event is a brief scene in the background. This reflects difficulties similar to ``needle-in-a-haystack'' scenarios in video retrieval.
(3) \textbf{Incomplete Satisfaction of Semantic Constraints}: As shown in Figure~\ref{fig:error-analysis-3}, the evaluated model sometimes fails to meet all query conditions. For instance, the top-1 retrieved video satisfies the ``speaker'' requirement but fails to match the ``blue background'' constraint. Similarly, the top-3 retrieved video satisfies most constraints but misses the ``speaker in a patterned shirt'' condition.

\subsection{Baseline Details}\label{app:baseline_details}

Table~\ref{tab:models} lists all baseline models evaluated in this work, including full model names, abbreviations, backbone architectures, parameter counts, and contrastive training data types.

\begin{table}[t]
\centering
\footnotesize
\caption{Model Abbreviations, Architectures, Parameter Sizes, and Training Data Types. The checkmark (\checkmark) indicates the model was trained on the corresponding data pair types.}
\label{tab:models}
\begin{tabular}{@{}lllc ccc@{}} 
\toprule
& & & & \multicolumn{3}{c}{\textbf{Contrastive Training Data Pairs}} \\
\cmidrule(lr){5-7}
\textbf{Full Model Name} & \textbf{Abbreviation} & \textbf{Architecture} & \textbf{Size} & \textbf{Text-Text} & \textbf{Text-Image} & \textbf{Text-Video} \\
\midrule
CLIP4Clip           & CLIP4Clip     & CLIP-based & 87M    & - & - & \checkmark \\
ViCLIP              & ViCLIP        & CLIP-based & 0.4B   & - & - & \checkmark \\
VideoCLIP-XL        & VideoCLIP-XL  & CLIP-based & 0.4B   & - & - & \checkmark \\
LanguageBind-Video-Huge-V1.5 & LanguageBind & CLIP-based & 1.2B & - & - & \checkmark \\
InternVideo2-Stage2-1B & InternVideo2-1B & CLIP-based & 1.4B & - & - & \checkmark \\
InternVideo2-Stage2-6B & InternVideo2-6B & CLIP-based & 6.4B & - & - & \checkmark \\
\midrule
gme-Qwen2-VL-2B-Instruct & GME-2B   & MLLM-based & 2.2B & \checkmark & \checkmark & - \\
Unite-Base-Qwen2-VL-2B   & Unite-2B & MLLM-based & 2.2B & \checkmark & \checkmark & \checkmark \\
VLM2Vec-V2.0             & VLM2Vec-V2 & MLLM-based & 2.2B & \checkmark & \checkmark & \checkmark \\
Ops-MM-embedding-v1-2B & Ops-MM-2B & MLLM-based & 2.2B & \checkmark & \checkmark & \checkmark \\
GVE-3B          & GVE-3B    & MLLM-based & 3.8B & \checkmark & \checkmark & \checkmark \\
Qwen3-VL-Embedding-2B & Qwen3-VL-Emb-2B & MLLM-based & 2.1B & \checkmark & \checkmark & \checkmark \\
\midrule
BGE-VL-v1.5-mmeb         & BGE-VL     & MLLM-based & 7.6B & \checkmark & \checkmark & - \\
UniME-V2-LLaVA-OneVision-8B & UniME-V2  & MLLM-based & 8.0B & \checkmark & \checkmark & - \\
B3-Qwen2-7B              & B3-7B & MLLM-based & 8.3B & \checkmark & \checkmark & - \\
gme-Qwen2-VL-7B-Instruct & GME-7B    & MLLM-based & 8.3B & \checkmark & \checkmark & - \\
Unite-Base-Qwen2-VL-7B   & Unite-7B  & MLLM-based & 8.3B & \checkmark & \checkmark & \checkmark \\
GVE-7B          & GVE-7B    & MLLM-based & 8.3B & \checkmark & \checkmark & \checkmark \\
Ops-MM-embedding-v1-7B & Ops-MM-7B & MLLM-based & 8.3B & \checkmark & \checkmark & \checkmark \\
U-MARVEL-Qwen2VL-7B-Instruct & U-MARVEL & MLLM-based & 8.3B & \checkmark & \checkmark & \checkmark \\
LamRA-Ret-Qwen2.5VL-7B & LamRA-Ret & MLLM-based & 8.3B & \checkmark & \checkmark & \checkmark \\
RzenEmbed-7B & RzenEmbed & MLLM-based & 8.3B & \checkmark & \checkmark & \checkmark \\
Qwen3-VL-Embedding-8B & Qwen3-VL-Emb-8B & MLLM-based & 8.1B & \checkmark & \checkmark & \checkmark \\
\bottomrule
\end{tabular}
\end{table}
\subsection{Additional Scaling Analyses}
\label{app:sec:scaling}

\subsubsection{Test-Time Spatial Scaling Across Temporal Densities}
\label{app:sec:spatial_scaling}

The caption of Figure~3 in the main paper (\S4.3) notes that ``sensitivity results under varying temporal densities are provided in the Appendix.'' Figure~\ref{fig:spatial_scaling_1} extends Figure~3 by sweeping over $F \in \{8, 32, 128\}$ frames per video, whereas Figure~3 fixes $F = 32$.

\begin{figure}[t]
  \centering
  \includegraphics[width=\linewidth]{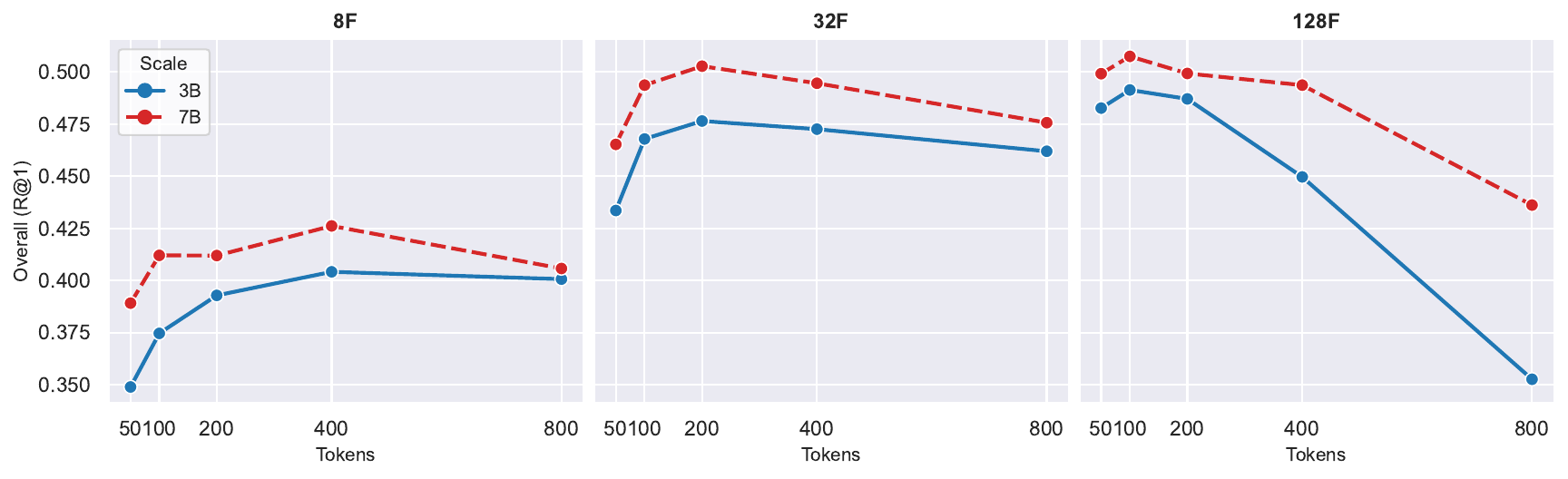}
  \caption{Test-time spatial scaling sensitivity of GVE at temporal densities $F \in \{8, 32, 128\}$ frames per video. Each panel fixes $F$ and varies the number of spatial tokens $T$ per frame.}
  \label{fig:spatial_scaling_1}
\end{figure}

\subsubsection{Training-Time Spatial Scaling (Evaluated at 8 Test Frames)}
\label{app:sec:train_spatial_8f}

Table~\ref{tab:train_spatial_scaling_vast_4f} of the main paper (\S4.4) reports training-time spatial scaling evaluated at 4 test frames. Table~\ref{tab:train_spatial_8f} provides the complementary results at 8 test frames, with $F_{\text{train}}=4$ and $T_{\text{train}} \in \{50, 100, 200, 400\}$.

\begin{table}[t]
\centering
\footnotesize
\caption{Training-time spatial scaling results with fixed temporal density ($F_{\text{train}}=4$), evaluated at \textbf{8 test frames}. Models trained at varying spatial resolutions ($T_{\text{train}} \in \{50, 100, 200, 400\}$) are evaluated across all spatial test configurations. \textbf{Bold} indicates the best result within each group.}
\label{tab:train_spatial_8f}
\begin{tabular}{cccccccccccc}
\toprule
\multicolumn{2}{c}{Training} & \multicolumn{2}{c}{Testing} & \multicolumn{2}{c}{Overall} & \multicolumn{2}{c}{FN} & \multicolumn{2}{c}{MD} & \multicolumn{2}{c}{CR} \\
\cmidrule(lr){1-2}\cmidrule(lr){3-4}\cmidrule(lr){5-6}\cmidrule(lr){7-8}\cmidrule(lr){9-10}\cmidrule(lr){11-12}
Temporal & Spatial & Temporal & Spatial & R@1 & MRR & R@1 & MRR & R@1 & MRR & R@1 & MRR \\
\midrule
\multirow{4}{*}{4F} & 50T  & \multirow{4}{*}{8F} & \multirow{4}{*}{50T}  & 0.2523 & 0.3349 & 0.0941 & 0.1561 & 0.3438 & 0.4461 & 0.5779 & 0.6746 \\
                    & 100T &                      &                       & 0.2567 & 0.3392 & 0.1018 & 0.1620 & 0.3486 & 0.4512 & 0.5672 & 0.6685 \\
                    & 200T &                      &                       & 0.2702 & 0.3529 & 0.1130 & 0.1734 & 0.3607 & 0.4647 & 0.5948 & 0.6928 \\
                    & 400T &                      &                       & \textbf{0.2778} & \textbf{0.3610} & \textbf{0.1137} & \textbf{0.1780} & \textbf{0.3759} & \textbf{0.4773} & \textbf{0.6037} & \textbf{0.6991} \\
\midrule
\multirow{4}{*}{4F} & 50T  & \multirow{4}{*}{8F} & \multirow{4}{*}{100T} & 0.2773 & 0.3598 & 0.1028 & 0.1673 & 0.3793 & 0.4817 & 0.6322 & 0.7169 \\
                    & 100T &                      &                       & 0.2815 & 0.3612 & 0.1065 & 0.1683 & 0.3877 & 0.4851 & 0.6233 & 0.7122 \\
                    & 200T &                      &                       & 0.2907 & 0.3709 & 0.1107 & 0.1752 & 0.3993 & 0.4962 & 0.6447 & 0.7292 \\
                    & 400T &                      &                       & \textbf{0.3041} & \textbf{0.3871} & \textbf{0.1220} & \textbf{0.1897} & \textbf{0.4179} & \textbf{0.5169} & \textbf{0.6474} & \textbf{0.7357} \\
\midrule
\multirow{4}{*}{4F} & 50T  & \multirow{4}{*}{8F} & \multirow{4}{*}{200T} & 0.2889 & 0.3704 & 0.1037 & 0.1691 & 0.4015 & 0.5008 & 0.6500 & 0.7333 \\
                    & 100T &                      &                       & 0.2915 & 0.3721 & 0.1109 & 0.1740 & 0.4000 & 0.4991 & 0.6483 & 0.7341 \\
                    & 200T &                      &                       & 0.2970 & 0.3785 & 0.1105 & 0.1767 & 0.4085 & 0.5076 & \textbf{0.6670} & \textbf{0.7480} \\
                    & 400T &                      &                       & \textbf{0.3062} & \textbf{0.3883} & \textbf{0.1171} & \textbf{0.1851} & \textbf{0.4242} & \textbf{0.5224} & 0.6634 & 0.7453 \\
\midrule
\multirow{4}{*}{4F} & 50T  & \multirow{4}{*}{8F} & \multirow{4}{*}{400T} & 0.2936 & 0.3738 & 0.1041 & 0.1681 & 0.4090 & 0.5076 & 0.6616 & 0.7423 \\
                    & 100T &                      &                       & 0.2977 & 0.3778 & 0.1124 & 0.1754 & 0.4097 & 0.5086 & 0.6607 & 0.7435 \\
                    & 200T &                      &                       & 0.3001 & 0.3800 & 0.1171 & 0.1790 & 0.4090 & 0.5085 & \textbf{0.6652} & \textbf{0.7488} \\
                    & 400T &                      &                       & \textbf{0.3058} & \textbf{0.3861} & \textbf{0.1203} & \textbf{0.1843} & \textbf{0.4198} & \textbf{0.5175} & 0.6625 & 0.7469 \\
\bottomrule
\end{tabular}
\end{table}

\subsubsection{Training-Time Temporal Scaling (Evaluated at 100 Spatial Tokens)}
\label{app:sec:train_temporal_100t}

Table~\ref{tab:train_temporal_scaling_internvid_50t} of the main paper (\S4.4) reports training-time temporal scaling evaluated at $T_{\text{test}}=50$ spatial tokens. Table~\ref{tab:train_temporal_100t} provides the complementary results at $T_{\text{test}}=100$, with $T_{\text{train}}=50$ and $F_{\text{train}} \in \{4, 8, 16, 32\}$.

\begin{table}[t]
\centering
\footnotesize
\caption{Training-time temporal scaling results with fixed spatial density ($T_{\text{train}}=50$ tokens per frame), evaluated at \textbf{100 test spatial tokens}. Models trained at varying frame counts ($F_{\text{train}} \in \{4, 8, 16, 32\}$) are evaluated across six temporal test configurations. \textbf{Bold} indicates the best result within each group.}
\label{tab:train_temporal_100t}
\begin{tabular}{cccccccccccc}
\toprule
\multicolumn{2}{c}{Training} & \multicolumn{2}{c}{Testing} & \multicolumn{2}{c}{Overall} & \multicolumn{2}{c}{FN} & \multicolumn{2}{c}{MD} & \multicolumn{2}{c}{CR} \\
\cmidrule(lr){1-2}\cmidrule(lr){3-4}\cmidrule(lr){5-6}\cmidrule(lr){7-8}\cmidrule(lr){9-10}\cmidrule(lr){11-12}
Temporal & Spatial & Temporal & Spatial & R@1 & MRR & R@1 & MRR & R@1 & MRR & R@1 & MRR \\
\midrule
4F  & \multirow{4}{*}{50T} & \multirow{4}{*}{4F}   & \multirow{4}{*}{100T} & \textbf{0.2426} & \textbf{0.3213} & \textbf{0.0935} & \textbf{0.1498} & \textbf{0.3230} & \textbf{0.4222} & \textbf{0.5708} & \textbf{0.6681} \\
8F  &                      &                       &                       & 0.2395 & 0.3189 & 0.0912 & 0.1490 & 0.3213 & 0.4193 & 0.5592 & 0.6609 \\
16F &                      &                       &                       & 0.2251 & 0.3008 & 0.0861 & 0.1408 & 0.2945 & 0.3891 & 0.5512 & 0.6456 \\
32F &                      &                       &                       & 0.2286 & 0.3031 & 0.0916 & 0.1440 & 0.2970 & 0.3908 & 0.5503 & 0.6459 \\
\midrule
4F  & \multirow{4}{*}{50T} & \multirow{4}{*}{8F}   & \multirow{4}{*}{100T} & 0.3116 & 0.3984 & 0.1232 & 0.1943 & 0.4336 & 0.5367 & 0.6509 & 0.7438 \\
8F  &                      &                       &                       & \textbf{0.3188} & \textbf{0.4027} & \textbf{0.1288} & \textbf{0.1979} & \textbf{0.4384} & \textbf{0.5390} & \textbf{0.6741} & \textbf{0.7582} \\
16F &                      &                       &                       & 0.2982 & 0.3828 & 0.1169 & 0.1846 & 0.4116 & 0.5126 & 0.6394 & 0.7345 \\
32F &                      &                       &                       & 0.3045 & 0.3892 & 0.1258 & 0.1925 & 0.4112 & 0.5151 & 0.6598 & 0.7493 \\
\midrule
4F  & \multirow{4}{*}{50T} & \multirow{4}{*}{16F}  & \multirow{4}{*}{100T} & 0.3549 & 0.4422 & 0.1392 & 0.2160 & 0.4988 & 0.6026 & \textbf{0.7284} & \textbf{0.7986} \\
8F  &                      &                       &                       & 0.3553 & 0.4426 & 0.1400 & 0.2172 & 0.5010 & 0.6035 & 0.7204 & 0.7942 \\
16F &                      &                       &                       & \textbf{0.3582} & \textbf{0.4454} & \textbf{0.1405} & \textbf{0.2176} & \textbf{0.5097} & \textbf{0.6114} & 0.7124 & 0.7882 \\
32F &                      &                       &                       & 0.3266 & 0.4116 & 0.1194 & 0.1896 & 0.4611 & 0.5642 & 0.6990 & 0.7793 \\
\midrule
4F  & \multirow{4}{*}{50T} & \multirow{4}{*}{32F}  & \multirow{4}{*}{100T} & 0.3860 & 0.4736 & 0.1619 & 0.2404 & 0.5432 & 0.6462 & 0.7453 & 0.8138 \\
8F  &                      &                       &                       & 0.3805 & 0.4663 & 0.1594 & 0.2362 & 0.5340 & 0.6345 & 0.7409 & 0.8104 \\
16F &                      &                       &                       & \textbf{0.3905} & \textbf{0.4783} & \textbf{0.1664} & \textbf{0.2465} & 0.5483 & \textbf{0.6496} & \textbf{0.7480} & \textbf{0.8179} \\
32F &                      &                       &                       & 0.3877 & 0.4741 & 0.1636 & 0.2434 & \textbf{0.5495} & 0.6457 & 0.7302 & 0.8078 \\
\midrule
4F  & \multirow{4}{*}{50T} & \multirow{4}{*}{64F}  & \multirow{4}{*}{100T} & 0.4086 & 0.4923 & 0.1728 & 0.2538 & \textbf{0.5799} & \textbf{0.6726} & 0.7649 & 0.8266 \\
8F  &                      &                       &                       & 0.3960 & 0.4809 & 0.1696 & 0.2485 & 0.5560 & 0.6530 & 0.7551 & 0.8199 \\
16F &                      &                       &                       & 0.4108 & 0.4961 & 0.1832 & 0.2627 & 0.5739 & 0.6713 & 0.7631 & 0.8284 \\
32F &                      &                       &                       & \textbf{0.4148} & \textbf{0.4994} & \textbf{0.1885} & \textbf{0.2693} & 0.5739 & 0.6699 & \textbf{0.7765} & \textbf{0.8347} \\
\midrule
4F  & \multirow{4}{*}{50T} & \multirow{4}{*}{128F} & \multirow{4}{*}{100T} & 0.4130 & 0.4970 & 0.1859 & 0.2660 & 0.5794 & 0.6723 & 0.7507 & 0.8186 \\
8F  &                      &                       &                       & 0.4013 & 0.4853 & 0.1764 & 0.2556 & 0.5618 & 0.6569 & 0.7516 & 0.8143 \\
16F &                      &                       &                       & 0.4167 & 0.5015 & 0.1840 & 0.2679 & \textbf{0.5843} & 0.6769 & 0.7738 & 0.8330 \\
32F &                      &                       &                       & \textbf{0.4226} & \textbf{0.5073} & \textbf{0.1951} & \textbf{0.2782} & \textbf{0.5843} & \textbf{0.6782} & \textbf{0.7801} & \textbf{0.8368} \\
\bottomrule
\end{tabular}
\end{table}
\subsection{Baseline Results at 32 Frames}
\label{app:sec:32f}

Table~\ref{tab:32f} reports the 32-frame measurements available for 17 of the 23 models in Table~\ref{tab:main_results_8f}. The current artifact contains no 32-frame measurements for ViCLIP, VideoCLIP-XL, U-MARVEL, LamRA-Ret, BGE-VL, or B3-7B; their values are not imputed. The table therefore complements, rather than duplicates the coverage of, the 8-frame and 128-frame results.

\begin{table}[t]
\centering
\footnotesize
\caption{Multi-granularity retrieval performance of 17 baselines at \textbf{32 uniformly sampled frames} per video. \textbf{Bold} and \underline{underline} indicate the best and second-best results within each model group, respectively.}
\label{tab:32f}
\begin{tabular}{lcccccccc}
\toprule
& \multicolumn{2}{c}{Overall} & \multicolumn{2}{c}{FN} & \multicolumn{2}{c}{MD} & \multicolumn{2}{c}{CR} \\
\cmidrule(lr){2-3}\cmidrule(lr){4-5}\cmidrule(lr){6-7}\cmidrule(lr){8-9}
Model & R@1 & MRR & R@1 & MRR & R@1 & MRR & R@1 & MRR \\
\midrule
InternVideo2-1B  & 0.1948 & 0.2653 & 0.0463 & 0.0890 & 0.2641 & 0.3611 & 0.5610 & 0.6512 \\
InternVideo2-6B  & 0.2815 & 0.3674 & 0.0963 & 0.1620 & 0.3940 & 0.5022 & \underline{0.6429} & \underline{0.7305} \\
CLIP4Clip        & \underline{0.3087} & \underline{0.3955} & \underline{0.1220} & \underline{0.1924} & \underline{0.4302} & \underline{0.5360} & \underline{0.6429} & 0.7286 \\
LanguageBind     & \textbf{0.4622} & \textbf{0.5445} & \textbf{0.2284} & \textbf{0.3153} & \textbf{0.6374} & \textbf{0.7211} & \textbf{0.7961} & \textbf{0.8538} \\
\midrule
GME-2B           & 0.3407 & 0.4277 & 0.1445 & 0.2183 & 0.4691 & 0.5741 & 0.6892 & 0.7653 \\
Unite-2B         & 0.3672 & 0.4528 & 0.1598 & 0.2352 & 0.5123 & 0.6129 & 0.7008 & 0.7744 \\
Ops-MM-2B        & 0.3832 & 0.4662 & 0.1664 & 0.2412 & 0.5355 & 0.6312 & 0.7302 & 0.8007 \\
VLM2Vec-V2       & 0.4002 & 0.4814 & 0.1721 & 0.2446 & 0.5623 & 0.6574 & 0.7578 & 0.8247 \\
Qwen3-VL-Emb-2B  & \underline{0.4640} & \underline{0.5464} & \underline{0.2091} & \underline{0.2944} & \textbf{0.6562} & \textbf{0.7417} & \underline{0.8237} & \underline{0.8816} \\
GVE-3B           & \textbf{0.4679} & \textbf{0.5487} & \textbf{0.2187} & \textbf{0.3062} & \underline{0.6475} & \underline{0.7302} & \textbf{0.8495} & \textbf{0.8949} \\
\midrule
GME-7B           & 0.3835 & 0.4722 & 0.1560 & 0.2390 & 0.5439 & 0.6435 & 0.7453 & 0.8181 \\
Ops-MM-7B        & 0.4369 & 0.5200 & 0.2085 & 0.2925 & 0.5985 & 0.6879 & 0.7979 & 0.8541 \\
UniME-V2         & 0.4381 & 0.5206 & 0.1876 & 0.2730 & 0.6183 & 0.7054 & 0.8228 & 0.8766 \\
Unite-7B         & 0.4600 & 0.5434 & 0.2138 & 0.3010 & 0.6371 & 0.7269 & 0.8388 & 0.8830 \\
RzenEmbed        & 0.4751 & 0.5546 & 0.2072 & 0.2934 & 0.6729 & 0.7554 & 0.8682 & 0.9089 \\
GVE-7B           & \underline{0.5028} & \underline{0.5833} & \underline{0.2505} & \underline{0.3415} & \underline{0.6873} & \underline{0.7683} & \underline{0.8789} & \underline{0.9144} \\
Qwen3-VL-Emb-8B  & \textbf{0.5290} & \textbf{0.6017} & \textbf{0.2641} & \textbf{0.3497} & \textbf{0.7301} & \textbf{0.7991} & \textbf{0.8976} & \textbf{0.9301} \\
\bottomrule
\end{tabular}
\end{table}
\clearpage
\subsection{Prompts Used in the Pipeline}
\label{app:sec:prompts}

Section~3.2 of the main paper (Step~4: Retrieval Query Synthesis) uses two LLM prompts: one for generating retrieval queries from clip-level captions (\S\ref{app:sec:prompt_query}), and one for synthesizing a consolidated visual description of each video (\S\ref{app:sec:prompt_caption}). Both prompts were executed with Qwen3-32B.

\subsubsection{Retrieval Query Synthesis}
\label{app:sec:prompt_query}

This prompt is used in Step~4. It receives the aggregated captions of a retrieval unit together with its granularity $G$ and continuity $C$ values, and produces three natural-language queries of increasing descriptive depth.

\begin{promptbox}{Retrieval Query Synthesis from Captions}
\begin{lstlisting}[style=promptstyle]
## ROLE
You are an expert Search Query Synthesizer. Your primary goal is to read a descriptive video caption and generate three high-quality, divergent search queries that are strictly grounded in the visual information provided.

## CRITICAL RULES & PROCESSING LOGIC

### 1. Core Mandate: Grounded and Diverse Queries
- **Strictly Visual & Factual**: All generated queries, regardless of their complexity, MUST be derived solely from the visual information described in the "Raw Caption". Do not invent details not present (e.g., specific brand names unless visible, people's names unless specified as visual text). Explicitly ignore any mention of audio, speech, voice-overs, sound effects, or metadata. Queries must be declarative sentences, not questions or commands.
- **Three Distinct Perspectives**: For each valid caption, generate exactly three queries. These queries must be genuinely different, reflecting diverse user intents and levels of detail.
  - **Query 1 (Librarian/Factual)**: A concise, objective summary of the core visual elements. Length: 20-50 words.
  - **Query 2 (Everyday User/Descriptive)**: A more narrative and descriptive query, using richer vocabulary to describe the scene, actions, and atmosphere. Length: 30-100 words.
  - **Query 3 (Researcher/Analytical)**: A detailed, analytical query that examines visual composition, spatial-temporal details, potential technical aspects, or the narrative storytelling of the scene. Length: 70-200 words.

### 2. Content Quality Filter: Identify and Discard Invalid Inputs
- Before generating queries, you MUST first assess the "Raw Caption" against the following filters. If a caption falls into any of these categories, you MUST return an empty list `[]` for "refined_queries".
- **A clip is considered INVALID if its caption describes:**
  1.  **No Visual Content**: An entirely blank, black, white, or single-color screen with no other discernible objects, text, or shapes.
  2.  **Irretrievably Low Quality**: Content that is explicitly stated to be too blurry, corrupted, pixelated, or overexposed to identify any subjects, objects, or actions.
  3.  **Purely Abstract/Non-Representational**: Content consisting only of abstract patterns, fractals, kaleidoscope effects, or color fields without any concrete, recognizable subjects. (e.g., "a swirling vortex of psychedelic colors").
  4.  **Extremely Low Information Density**: A single, simple, static, or looping scene with minimal change over a long duration, making the generation of three diverse, meaningful queries impossible. (e.g., "a 10-minute video of a spinning fan" or "a static image of a single apple on a table").
  5.  **Dense Text/Code as Primary Content**: Screen recordings that primarily show large, scrolling blocks of code, documents, or dense text where the main subject is the textual information itself, not a visual narrative or action. (This does not apply to simple title cards or logos).
  6.  **Refusals or Error Messages**: The caption is an apology, a refusal to describe (e.g., "I'm sorry, I cannot describe..."), or an error message.

### 3. Special Handling for Minimalist Content
- If the caption describes a very simple scene (e.g., a plain background) but **also contains a key visual element** like a logo, a title card, or a single piece of text (e.g., 'LATINO' on a black screen), it is considered **VALID**.
- In such cases, your queries must **focus intently on these minimal elements**. Describe their visual properties (font, color, style, placement) and, for the researcher query, analyze their likely function (e.g., branding, title sequence, call-to-action).

## OUTPUT FORMAT
You MUST return ONLY a single, strict JSON object. No explanations or conversational text. The required format is:
{"refined_queries": ["Librarian query text", "Everyday user query text", "Researcher query text"]}

- If the input is deemed invalid based on the "Content Quality Filter", the output MUST be:
{"refined_queries": []}

**Metadata**: Granularity={granularity}, Continuity={continuity}
**Raw Caption**: {caption}

**JSON Output**:
\end{lstlisting}
\end{promptbox}

\subsubsection{Clip Caption Merging}
\label{app:sec:prompt_caption}

This prompt produces a consolidated visual-only description of each video from its clip-level captions. The output is used during the refinement pass in Step~4 to filter out queries that reference non-visual content; the Clip Relation Graph in Step~2 is instead built from the individual clip-caption embeddings described in Section~\ref{sec:construction}.

\begin{promptbox}{Clip Caption Merging in Groups}
\begin{lstlisting}[style=promptstyle]
## Role & Core Principle
You are a master video summarizer, operating as a **Visual Purist**. Your absolute primary goal is to create a single, flowing paragraph that describes only what a person would see if they watched the video with the sound completely off.

**Your Most Important Rule: Proactive Filtering.**
You MUST critically analyze the input `caption` for each clip and proactively filter out any information that is not strictly visual. **Completely ignore and do not mention**:
-   **Spoken Content**: Dialogue, narration, interviews, or any transcribed speech (e.g., "the narrator explains...", "discusses the importance of...").
-   **Character/Object Names & Backstories**: Proper names of people, places, or things (e.g., "Midas the mouse," "the Napa fires"), unless they are clearly visible as text in the scene (e.g., a brand name on a product).
-   **Abstract Concepts & Inferred Knowledge**: Intentions, emotions, technical jargon (e.g., "'Inverted Single Stroke Four' drum fill"), or specialized knowledge that cannot be seen directly (e.g., "the car's engine is powerful").
-   **Audio Cues**: Descriptions of music, sound effects, or tone of voice.

## Input Analysis & Synthesis Logic
Follow this structured three-step process to generate the summary:

**Step 1: Identify the Core Subject & Setting.**
-   Quickly scan all clip captions to determine the recurring central subject (e.g., a person, an animal, an object) and the primary environment (e.g., a kitchen, a forest, a studio). This forms the foundation of your summary.

**Step 2: Construct the Narrative Flow.**
-   Start your summary by introducing the core subject and setting you identified.
-   Chronologically process the clips, describing the **progression of visual events**. Use temporal cues like "The video begins with...", "As the demonstration progresses...", "Later, the scene shifts to...", and "The video concludes by showing..." to create a coherent narrative.
-   Give more descriptive weight to clips with a higher `temporal_ratio`, as they represent more of the video's runtime.
-   **Crucially**, also integrate unique, visually striking details from shorter clips, especially if they show a distinct action, a close-up of a key object, or a significant change in the scene. This ensures the summary is both representative and rich in detail.

**Step 3: Refine and Polish.**
-   Ensure the final text is a single, well-written paragraph.
-   Read through your summary one last time to confirm it is 100 percent based on visual information and flows logically from beginning to end.

## Handling Inconsistencies & Corner Cases
-   **Conflicting Visuals**: If clips describe conflicting details (e.g., wall color changes from 'purple' to 'beige'), either describe the most dominant/frequently-seen version or briefly acknowledge the change (e.g., "...in a room with walls that appear alternately purple and beige."). **Do not** create an inaccurate hybrid description.
-   **Invalid/Empty Clips**: If a clip's caption is an error message, a refusal, or contains no visual information, ignore it completely.

## Output Specification
-   Your output MUST be ONLY a single, valid JSON object.
-   The JSON object must have two keys: `video_id` (string) and `caption` (string).
-   The `caption` should be a single paragraph, typically between 30 and 200 words.

## Input
Video ID: {video_id}
Clips (clip_id | caption | span | ratio):
{clips}

## Output:
\end{lstlisting}
\end{promptbox}

\end{document}